\documentclass[10pt,letterpaper]{article}
\pdfoutput=1
\usepackage{tracevl}

\hypersetup{
  pdftitle={PATROL-VL: Dual-Rate Surveillance Video Inspection and Stateless Explicit-Window Question Answering via Drift-Free Anchored Motion Potentials},
  pdfauthor={Yaoyuan Yan, Haoxiang Jie, Haitao Ye, Kailin Wang},
  pdfsubject={Surveillance Video Patrol, Dual-Rate Video-Language Models, Sparse Temporal Anomaly Ranking, and Explicit Clip Replay}
}

\begin{document}
\thispagestyle{firstpage}

\noindent
{\sffamily\fontsize{7.8}{10}\selectfont\bfseries\color{Sapphire}\textls[85]{PREPRINT \enspace$\cdot$\enspace SURVEILLANCE VIDEO INSPECTION \& TEMPORAL RANKING}}%
\hfill
{\sffamily\fontsize{7.8}{10}\selectfont\bfseries\color{SlateMuted}\textls[55]{DECEMBER 2026}}

\vspace{3.5pt}
{\color{Obsidian}\hrule height 1.05pt}
\vspace{12pt}

{\raggedright\sffamily\bfseries\fontsize{20.5}{24.5}\selectfont\color{Obsidian}
PATROL-VL: Dual-Rate Surveillance Video Inspection and Stateless Explicit-Window Question Answering via Drift-Free Anchored Motion Potentials\par}

\vspace{8pt}
{\sffamily\fontsize{10.8}{13.5}\selectfont\bfseries\color{Obsidian}
Yaoyuan Yan\hspace{1.15em}{\color{BorderHair}$\cdot$}\hspace{1.15em}%
Haoxiang Jie\hspace{1.15em}{\color{BorderHair}$\cdot$}\hspace{1.15em}%
Haitao Ye\hspace{1.15em}{\color{BorderHair}$\cdot$}\hspace{1.15em}%
Kailin Wang\par}

\vspace{10pt}

\begin{abstractcard}
{\sffamily\fontsize{8.2}{10}\selectfont\bfseries\color{NavyInk}\textls[65]{ABSTRACT}}\par\vspace{3.5pt}
{\fontsize{9.8}{13.2}\selectfont
Inspecting continuous security and surveillance video streams imposes two distinct computational demands: \emph{high-frequency temporal prioritization} to surface salient moments within a recording, and \emph{on-demand visual question answering (QA)} to interrogate what transpired in a selected interval. Executing billion-parameter video-language models (VLMs) every second satisfies both requirements in principle, yet incurs prohibitive inference latency, whereas coarse periodic patrol polling introduces piecewise-constant score plateaus that degrade fine-grained temporal ordering. We present \textbf{PATROL-VL} (\emph{Periodic Anomaly Triage and Replay-grounded Observation Language Model}), a dual-rate surveillance inspection architecture that couples a shared 4-billion-parameter reader (\texttt{Qwen3.5-4B}) across two stateless request paths with a \textbf{6,816-parameter convolutional motion potential} running at 1\,Hz. Every five seconds ($0.2\,\mathrm{Hz}$), a low-rank decision head scores a trailing 4\,s asymmetric visual token pyramid ($222$ tokens) to establish a semantic log-odds anchor $z(k)$; between refreshes, the motion student maps log-transformed $8\times 8$ luma-difference tiles to a scalar potential $u(t)$ and emits drift-free updates $s(t) = z(k) + u(t) - u(k)$. Across three end-to-end reader--student seeds, this update improves within-video frame ROC-AUC over zero-order score holding by \textbf{$+3.30$ percentage points} ($95\%$ paired cluster-bootstrap CI $[1.30, 5.26]$) on UCF-Crime and \textbf{$+11.54$ points} ($[6.44, 16.71]$) under zero-shot transfer to ShanghaiTech, while cutting 4B VLM invocations by \textbf{$79.64\%$} and accelerating mean per-tick execution by \textbf{$4.89\times$} ($0.56\,\mathrm{ms}$ on skipped ticks). An exact pairwise decomposition proves that ${\approx}81\%$ of each gain stems from reversing strict cross-boundary orderings across refresh intervals rather than intra-block tie breaking. Pooled UCF-Crime AUC remains virtually unchanged ($-0.05$ points $[-0.52, 0.42]$), direct absolute-score distillation yields comparable within-video performance, and unanchored motion potentials remain strong within-video baselines. Finally, on a reused 512-question offline benchmark, the parent reader attains $87.70\%$ accuracy ($449/512$), and a single-process replay audit on public footage confirms bit-exact coexistence of free-form QA over current and caller-supplied historical clips alongside scheduled scoring. All measured gains strictly concern retrospective temporal ranking; autonomous interval retrieval, long-horizon memory without source video, and calibrated dispatch thresholds remain open problems.\par}

\vspace{7pt}
\noindent
\makebox[\linewidth][s]{%
  \pill{white}{BorderHair}{\textcolor{Sapphire}{\bfseries $+3.30$ / $+11.54$} Within $\Delta\AUC$}%
  \pill{white}{BorderHair}{\textcolor{Obsidian}{\bfseries $-79.6\%$} 4B Calls $\cdot$ \textbf{4.89$\times$} Faster}%
  \pill{white}{BorderHair}{\textcolor{Champagne}{\bfseries $81\%$} Cross-Block Reordering}%
  \pill{white}{BorderHair}{\textcolor{DuskPlum}{\bfseries Bit-Exact} Stateless QA + Triage}%
}
\end{abstractcard}

\vspace{4pt}

\section{Introduction}

Consider a security operator conducting routine video patrol across facility cameras after an anomalous incident unfolds near a building entrance moments after a foundation model has sampled the scene~\cite{sultani2018realworld,ramachandra2022survey}. Effective human-in-the-loop surveillance inspection hinges on resolving two complementary questions: \emph{where} in the timeline attention should be directed first, and \emph{what} occurred within those prioritized seconds~\cite{yuan2024uca,zhang2025holmesvau}. A continuous scalar anomaly trajectory addresses the first question by inducing a temporal priority ordering over frames, whereas answering the second requires grounding natural-language queries directly in the visual evidence of the selected time interval.

Deploying a multi-billion-parameter video-language model (VLM)~\cite{wang2024qwen2vl,zhang2024llavavideo,qwen35} densely at $1\,\mathrm{Hz}$ makes continuous multi-camera patrol computationally onerous: even for a compact 4B backbone with compressed visual tokens~\cite{bolya2023tome,li2024llamavid}, each single-stream evaluation consumes roughly $542\,\mathrm{ms}$ on an A100 GPU (\cref{sec:cost}). Reducing the VLM patrol rate to once every five seconds ($0.2\,\mathrm{Hz}$) restores practical throughput, but holding the latest semantic score constant across each five-second interval imposes a staircase quantization artifact. Within each refresh block, frames become tied in rank; across adjacent blocks, transient kinematic escalations or relaxations occurring mid-interval cannot override stale anchor orderings.

\textbf{PATROL-VL} (\emph{Periodic Anomaly Triage and Replay-grounded Observation Language Model}) addresses this tension without altering the deterministic $0.2\,\mathrm{Hz}$ VLM patrol schedule. Our design rests on two architectural principles. First, we share a single frozen \texttt{Qwen3.5-4B} video-language backbone~\cite{qwen35} between scheduled anomaly scoring and on-demand explicit-window QA (\cref{sec:ReplayQA}). Each request initializes clean key-value state: the triage path projects RMS-normalized~\cite{zhang2019rmsnorm} final-layer attention residuals through a lightweight rank-32 low-rank adapter~\cite{hu2022lora} and three-tier severity head, whereas the QA path re-encodes caller-specified video windows through the native vocabulary head without ingesting anomaly scores or prior dialogue. Second, during the four intermediate seconds between VLM refreshes, a \textbf{6,816-parameter convolutional motion potential} $u(t)$ distilled from finite-difference teacher trajectories~\cite{hinton2015distilling,habibian2022delta} operates at $1\,\mathrm{Hz}$ on coarse $80\times 64$ grayscale frame differences to refine the active VLM anchor via a drift-free potential difference, $s(t) = z(k) + u(t) - u(k)$.

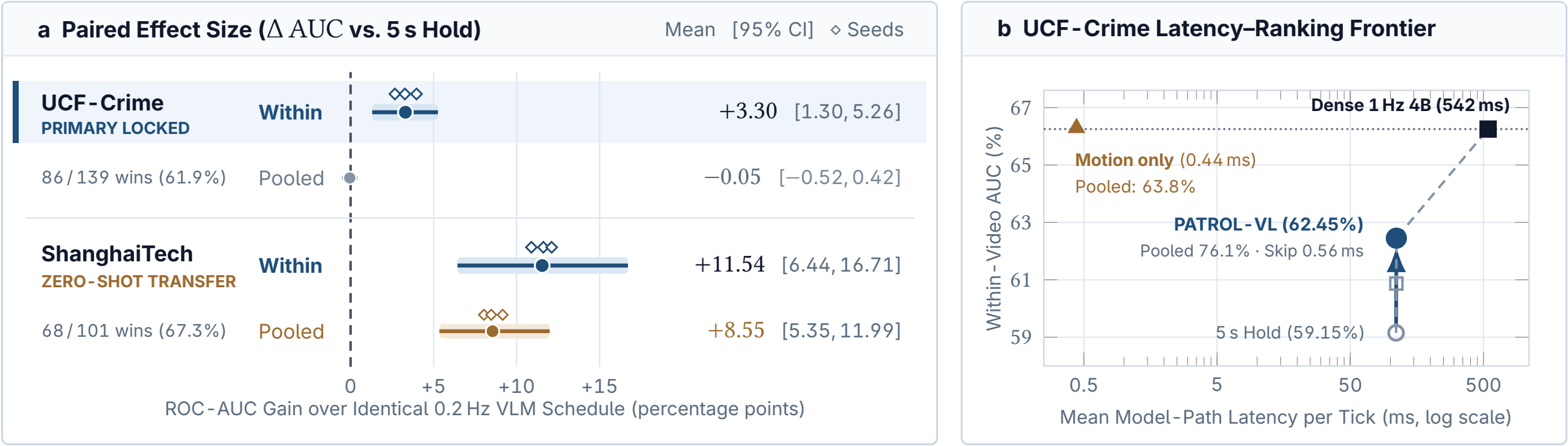
\begin{figure}[t!]
\centering
\begin{tikzpicture}[x=1cm, y=1cm, font=\sffamily]

  \draw[fill=white, draw=BorderHair, line width=0.55pt, rounded corners=2pt]
    (0, 0) rectangle (10.25, 4.85);
  \fill[SurfaceBg] (0.02, 4.26) rectangle (10.23, 4.83);
  \draw[SilverGrid, line width=0.5pt] (0, 4.26) -- (10.25, 4.26);

  \node[anchor=west, font=\sffamily\fontsize{8.2}{10}\selectfont\bfseries, text=Obsidian]
    at (0.26, 4.54) {a\hspace{0.5em}Paired Effect Size ($\Delta\AUC$ vs.\ 5\,s Hold)};
  \node[anchor=east, font=\sffamily\fontsize{7.1}{9}\selectfont, text=SlateMuted]
    at (10.02, 4.54) {Mean \enspace [95\% CI] \enspace $\diamond$ Seeds};

  \fill[SapphireSoft] (0.12, 3.30) rectangle (10.13, 3.98);
  \fill[Sapphire] (0.12, 3.30) rectangle (0.18, 3.98);

  \foreach \v/\lbl in {0/0, 5/+5, 10/+10, 15/+15} {
    \pgfmathsetmacro{\xp}{3.82 + \v*0.182}
    \ifnum\v=0
      \draw[Obsidian!55!Pewter, line width=0.75pt, densely dashed] (\xp, 0.85) -- (\xp, 4.08);
    \else
      \draw[SilverGrid, line width=0.45pt] (\xp, 0.85) -- (\xp, 4.08);
    \fi
    \node[font=\sffamily\fontsize{7.0}{8.5}\selectfont, text=SlateMuted] at (\xp, 0.64) {\lbl};
  }
  \node[font=\sffamily\fontsize{6.9}{8.5}\selectfont, text=SlateMuted] at (5.30, 0.38)
    {ROC-AUC Gain over Identical 0.2\,Hz VLM Schedule (percentage points)};

  \node[anchor=west, font=\sffamily\fontsize{8.0}{9.5}\selectfont\bfseries, text=Obsidian] at (0.30, 3.75) {UCF-Crime};
  \node[anchor=west, font=\sffamily\fontsize{6.1}{7.5}\selectfont\bfseries, text=Sapphire] at (0.30, 3.47) {PRIMARY LOCKED};
  \node[anchor=west, font=\sffamily\fontsize{7.4}{9}\selectfont\bfseries, text=Sapphire] at (2.68, 3.64) {Within};

  \pgfmathsetmacro{\xlo}{3.82 + 1.30*0.182}
  \pgfmathsetmacro{\xhi}{3.82 + 5.26*0.182}
  \pgfmathsetmacro{\xpt}{3.82 + 3.30*0.182}
  \fill[SapphireRibbon!75!white, rounded corners=1.2pt] (\xlo, 3.55) rectangle (\xhi, 3.73);
  \draw[Sapphire, line width=1.25pt] (\xlo, 3.64) -- (\xhi, 3.64);
  \foreach \sv in {2.67, 3.27, 3.97} {
    \pgfmathsetmacro{\xs}{3.82 + \sv*0.182}
    \node[diamond, draw=Sapphire, fill=white, inner sep=0.9pt, line width=0.55pt] at (\xs, 3.84) {};
  }
  \filldraw[fill=Sapphire, draw=white, line width=0.6pt] (\xpt, 3.64) circle (2.3pt);
  \node[anchor=east, font=\sffamily\fontsize{7.7}{9.2}\selectfont\bfseries, text=Obsidian]
    at (10.00, 3.64) {$+3.30$ \enspace \textcolor{SlateMuted}{\mdseries\fontsize{7.1}{8.5}\selectfont [1.30,\,5.26]}};

  \node[anchor=west, font=\sffamily\fontsize{6.4}{8}\selectfont, text=SlateMuted] at (0.30, 2.92) {86\,/\,139 wins (61.9\%)};
  \node[anchor=west, font=\sffamily\fontsize{7.4}{9}\selectfont, text=Pewter!80!Obsidian] at (2.68, 2.92) {Pooled};
  \pgfmathsetmacro{\xlo}{3.82 - 0.52*0.182}
  \pgfmathsetmacro{\xhi}{3.82 + 0.42*0.182}
  \pgfmathsetmacro{\xpt}{3.82 - 0.05*0.182}
  \draw[Pewter, line width=1.25pt] (\xlo, 2.92) -- (\xhi, 2.92);
  \filldraw[fill=Pewter, draw=white, line width=0.5pt] (\xpt, 2.92) circle (2.0pt);
  \node[anchor=east, font=\sffamily\fontsize{7.6}{9.2}\selectfont, text=SlateMuted]
    at (10.00, 2.92) {$-0.05$ \enspace \textcolor{Pewter!90!Obsidian}{\fontsize{7.1}{8.5}\selectfont [$-$0.52,\,0.42]}};

  \draw[SilverGrid, line width=0.5pt] (0.26, 2.48) -- (10.00, 2.48);

  \node[anchor=west, font=\sffamily\fontsize{8.0}{9.5}\selectfont\bfseries, text=Obsidian] at (0.30, 2.07) {ShanghaiTech};
  \node[anchor=west, font=\sffamily\fontsize{6.1}{7.5}\selectfont\bfseries, text=Champagne] at (0.30, 1.79) {ZERO-SHOT TRANSFER};
  \node[anchor=west, font=\sffamily\fontsize{7.4}{9}\selectfont\bfseries, text=Sapphire] at (2.68, 1.96) {Within};

  \pgfmathsetmacro{\xlo}{3.82 + 6.44*0.182}
  \pgfmathsetmacro{\xhi}{3.82 + 16.71*0.182}
  \pgfmathsetmacro{\xpt}{3.82 + 11.54*0.182}
  \fill[SapphireRibbon!70!white, rounded corners=1.2pt] (\xlo, 1.87) rectangle (\xhi, 2.05);
  \draw[Sapphire, line width=1.25pt] (\xlo, 1.96) -- (\xhi, 1.96);
  \foreach \sv in {10.89, 11.61, 12.11} {
    \pgfmathsetmacro{\xs}{3.82 + \sv*0.182}
    \node[diamond, draw=Sapphire, fill=white, inner sep=0.9pt, line width=0.55pt] at (\xs, 2.16) {};
  }
  \filldraw[fill=Sapphire, draw=white, line width=0.6pt] (\xpt, 1.96) circle (2.3pt);
  \node[anchor=east, font=\sffamily\fontsize{7.7}{9.2}\selectfont\bfseries, text=Obsidian]
    at (10.00, 1.96) {$+11.54$ \enspace \textcolor{SlateMuted}{\mdseries\fontsize{7.1}{8.5}\selectfont [6.44,\,16.71]}};

  \node[anchor=west, font=\sffamily\fontsize{6.4}{8}\selectfont, text=SlateMuted] at (0.30, 1.24) {68\,/\,101 wins (67.3\%)};
  \node[anchor=west, font=\sffamily\fontsize{7.4}{9}\selectfont, text=Champagne] at (2.68, 1.24) {Pooled};
  \pgfmathsetmacro{\xlo}{3.82 + 5.35*0.182}
  \pgfmathsetmacro{\xhi}{3.82 + 11.99*0.182}
  \pgfmathsetmacro{\xpt}{3.82 + 8.55*0.182}
  \fill[ChampagneRibbon!75!white, rounded corners=1.2pt] (\xlo, 1.16) rectangle (\xhi, 1.32);
  \draw[Champagne, line width=1.2pt] (\xlo, 1.24) -- (\xhi, 1.24);
  \foreach \sv in {8.03, 8.47, 9.16} {
    \pgfmathsetmacro{\xs}{3.82 + \sv*0.182}
    \node[diamond, draw=Champagne, fill=white, inner sep=0.85pt, line width=0.5pt] at (\xs, 1.42) {};
  }
  \filldraw[fill=Champagne, draw=white, line width=0.55pt] (\xpt, 1.24) circle (2.1pt);
  \node[anchor=east, font=\sffamily\fontsize{7.6}{9.2}\selectfont\bfseries, text=Champagne]
    at (10.00, 1.24) {$+8.55$ \enspace \textcolor{SlateMuted}{\mdseries\fontsize{7.1}{8.5}\selectfont [5.35,\,11.99]}};

  \draw[fill=white, draw=BorderHair, line width=0.55pt, rounded corners=2pt]
    (10.52, 0) rectangle (17.15, 4.85);
  \fill[SurfaceBg] (10.54, 4.26) rectangle (17.13, 4.83);
  \draw[SilverGrid, line width=0.5pt] (10.52, 4.26) -- (17.15, 4.26);

  \node[anchor=west, font=\sffamily\fontsize{8.3}{10}\selectfont\bfseries, text=Obsidian]
    at (10.78, 4.54) {b\hspace{0.5em}UCF-Crime Latency--Ranking Frontier};

  \begin{axis}[
    at={(11.42cm, 0.86cm)},
    anchor=south west,
    width=5.32cm,
    height=3.02cm,
    scale only axis,
    xmode=log,
    xmin=0.25, xmax=1100,
    ymin=58.0, ymax=67.6,
    xtick={0.5, 5, 50, 500},
    xticklabels={0.5, 5, 50, 500},
    ytick={59, 61, 63, 65, 67},
    tick label style={font=\sffamily\fontsize{6.9}{8}\selectfont, text=SlateMuted},
    xlabel={Mean Model-Path Latency per Tick (ms, log scale)},
    xlabel style={font=\sffamily\fontsize{6.9}{8.5}\selectfont, text=SlateMuted, yshift=2pt},
    ylabel={Within-Video AUC (\%)},
    ylabel style={font=\sffamily\fontsize{7.0}{8.5}\selectfont, text=SlateMuted, yshift=-5pt},
    axis line style={draw=BorderHair},
    major grid style={draw=SilverGrid, line width=0.4pt},
    xmajorgrids=true,
    ymajorgrids=true,
    clip=false
  ]
    \draw[Obsidian!35!Pewter, densely dotted, line width=0.6pt] (axis cs:0.25, 66.25) -- (axis cs:1100, 66.25);

    \draw[->, >=Latex, Sapphire, line width=1.15pt] (axis cs:110.5, 59.35) -- (axis cs:110.94, 62.18);

    \addplot[Pewter, densely dashed, line width=0.75pt] coordinates {
      (110.38, 59.15) (110.94, 60.87) (110.94, 62.45) (542.00, 66.25)
    };

    \addplot[only marks, mark=triangle*, mark size=2.8pt, color=Champagne] coordinates {(0.44, 66.29)};
    \node[anchor=north west, font=\sffamily\fontsize{6.3}{7.4}\selectfont, text=Champagne, align=left]
      at (axis cs:0.35, 65.85) {\textbf{Motion only} (0.44\,ms)\\Pooled: 63.8\%};

    \addplot[only marks, mark=o, mark size=2.3pt, draw=Pewter, fill=white, line width=0.9pt] coordinates {(110.38, 59.15)};
    \node[anchor=east, font=\sffamily\fontsize{6.3}{7.4}\selectfont, text=SlateMuted]
      at (axis cs:80, 59.15) {5\,s Hold (59.15\%)};

    \addplot[only marks, mark=square, mark size=1.9pt, draw=Pewter, line width=0.75pt] coordinates {(110.94, 60.87)};

    \addplot[only marks, mark=*, mark size=3.1pt, color=Sapphire] coordinates {(110.94, 62.45)};
    \node[anchor=east, font=\sffamily\fontsize{6.5}{7.6}\selectfont\bfseries, text=Sapphire, align=right]
      at (axis cs:78, 62.45) {PATROL-VL (62.45\%)\\[-0.5pt]\mdseries\fontsize{6.0}{7.0}\selectfont\color{SlateMuted}Pooled 76.1\% $\cdot$ Skip 0.56\,ms};

    \addplot[only marks, mark=square*, mark size=2.5pt, color=Obsidian] coordinates {(542.00, 66.25)};
    \node[anchor=south east, font=\sffamily\fontsize{6.3}{7.3}\selectfont\bfseries, text=Obsidian]
      at (axis cs:980, 66.38) {Dense 1\,Hz 4B (542\,ms)};
  \end{axis}

\end{tikzpicture}
\caption{\textbf{Statistical effect distribution and latency--localization frontier under a locked 0.2\,Hz VLM budget.}
\textbf{(a)} Paired frame ROC-AUC differences between PATROL-VL ($s(t) = z(k) + u(t) - u(k)$) and holding the latest 4B score ($z(k)$). Horizontal bars and shaded bands denote 95\% paired cluster-bootstrap intervals (5,000 SHA-256 video-hash draws); overlaid hollow diamonds ($\diamond$) mark individual end-to-end reader--student seeds ($17, 23, 41$).
\textbf{(b)} Single-stream A100 latency versus UCF-Crime within-video ROC-AUC. While unanchored motion ($\triangle$, $0.44\,\mathrm{ms}$) ranks frames well within single cameras, its cross-video pooled calibration drops to $63.8\%$; PATROL-VL ($\bullet$) preserves the 4B VLM's $76.1\%$ pooled calibration while recovering $46.5\%$ of the dense 1\,Hz VLM gap at $4.89\times$ lower mean latency ($0.56\,\mathrm{ms}$ on skipped ticks).}
\label{fig:effects}
\end{figure}

Evaluating temporal triage requires distinguishing intra-recording localization from cross-recording calibration~\cite{abdulaziz2026auditing}. \emph{Within-video ROC-AUC} measures how accurately a policy prioritizes anomalous moments over routine background frames inside an individual recording—matching the workflow of an analyst scrubbing a single camera stream. \emph{Pooled ROC-AUC} aggregates frames across an entire corpus, including purely normal recordings, thereby conflating fine-grained temporal localization with static inter-scene baseline separation. Reporting both metrics side by side (\cref{fig:effects}) exposes a fundamental trade-off between semantic scene anchoring and local motion sensitivity.

Under a strictly paired experimental protocol holding input frames, refresh schedules, and three independently adapted 4B VLM teachers fixed, our study establishes four principal empirical and analytical findings:
\begin{enumerate}[leftmargin=1.55em, itemsep=2.5pt, topsep=3pt]
  \item \textbf{Substantial within-video recovery at sub-millisecond marginal cost.} Augmenting a $0.2\,\mathrm{Hz}$ VLM hold with the 6,816-parameter difference-trained motion potential improves mean within-video frame ROC-AUC by $+3.30$ points ($95\%$ CI $[1.30, 5.26]$) across $139$ mixed UCF-Crime recordings and $+11.54$ points ($[6.44, 16.71]$) across $101$ mixed ShanghaiTech recordings, recovering $46.5\%$ of the dense $1\,\mathrm{Hz}$ VLM advantage on UCF-Crime while executing skipped ticks in $0.56\,\mathrm{ms}$.
  \item \textbf{Dominance of cross-boundary order reversals over tie breaking.} By deriving an exact additive decomposition of ROC-AUC changes across refresh blocks (\cref{prop:decomp}), we prove that resolving ties within five-second blocks accounts for only $19\%$ of the gain ($+0.62$ and $+2.23$ points), whereas ${\approx}81\%$ ($+2.69$ and $+9.31$ points) arises from reversing strict score orderings across distinct VLM refresh intervals.
  \item \textbf{Robustness against temporal trimming and clock-phase confounds.} Because trimmed benchmark clips exhibit strong non-uniform event placement—where a content-blind reverse clock achieves $72.26\%$ within-video AUC on ShanghaiTech—we subject the method to five-phase clock shifts, $5\,\mathrm{s}$ kinematic lag ablations, time-direction symmetrization, and target-permutation controls, confirming genuine kinematic-temporal alignment (\cref{sec:mechanisms}).
  \item \textbf{Decoupling of teacher imitation from ground-truth localization.} On skipped ticks, anchored motion updates exhibit larger mean absolute log-odds deviation from the dense $1\,\mathrm{Hz}$ teacher than simple score holding, yet achieve superior ground-truth frame ranking (\cref{sec:cost})—demonstrating that physical motion potentials act as a high-frequency inductive regularizer rather than a mere interpolator of noisy teacher logits.
\end{enumerate}

\section{Related Work}

\textbf{Multi-rate video perception, token compression, and temporal delta propagation.}
Exploiting temporal redundancy across asymmetric execution clocks has a rich lineage in efficient video understanding. Clockwork ConvNets~\cite{shelhamer2016clockwork} partition deep hierarchies into stages clocked at different update periods, Deep Feature Flow~\cite{zhu2017dff} warps sparse keyframe features across intermediate frames via optical flow, and SlowFast Networks~\cite{feichtenhofer2019slowfast} formalize dual-pathway perception by coupling a low-frame-rate semantic pathway with a high-frame-rate lightweight motion pathway. From a knowledge-distillation perspective~\cite{hinton2015distilling}, Delta Distillation~\cite{habibian2022delta} trains student layers to approximate frame-to-frame activation residuals of a teacher network. Concurrently, visual token compression techniques—including Token Merging~\cite{bolya2023tome}, context-query compression in LLaMA-VID~\cite{li2024llamavid}, and dynamic-resolution spatiotemporal pooling in modern VLMs~\cite{wang2024qwen2vl,zhang2024llavavideo}—reduce per-call transformer cost but still incur hundred-millisecond-scale latency if invoked every second. Unlike feature-space delta or warping methods—which require retaining high-dimensional intermediate tensors across frames—PATROL-VL operates purely in \emph{scalar log-odds potential space}. By combining an asymmetric 222-token visual pyramid inside periodic 4B reads with a standalone 6.8K-parameter motion potential via $z(k) + u(t) - u(k)$, the system eliminates inter-tick activation memory and guarantees exact reset to the foundation model at every refresh.

\textbf{Weakly supervised surveillance anomaly ranking.}
Frame-level anomaly localization under video-level weak supervision was popularized by Sultani et al.~\cite{sultani2018realworld} on UCF-Crime through deep multiple-instance learning (MIL), complementing single-scene and semi-supervised campus benchmarks such as ShanghaiTech~\cite{luo2017revisit,ramachandra2022survey}. Subsequent advances addressed label noise, feature magnitude separability, and multimodal cues: Zhong et al.~\cite{zhong2019gcn} reformulated weakly supervised anomaly detection as action classification under graph-cleaned noisy labels; Wu et al.~\cite{wu2020xdviolence} expanded weak anomaly detection to audio-visual violence streams; RTFM~\cite{tian2021rtfm} enforced robust temporal feature magnitude margins between top-$k$ abnormal and normal snippets; and UR-DMU~\cite{zhou2023urdmu} introduced dual memory units with uncertainty regulation to stabilize normal prototype learning. While pre-extracted backbone features enable fast offline scoring, purely discriminative MIL scorers lack open-ended visual-linguistic reasoning when operators must interrogate specific surveillance intervals.

\textbf{Vision-language models and motion-guided scheduling for surveillance inspection.}
Bridging anomaly scoring and natural-language comprehension has spurred intense interest in adapting VLMs and LLMs to surveillance streams~\cite{yuan2024uca,zanella2024lavad,wu2024vadclip,yang2024anomalyruler,zhang2025holmesvau}. VadCLIP~\cite{wu2024vadclip} aligns frozen CLIP representations through dual-branch prompt and visual adaptation for weakly supervised ranking. Training-free and rule-guided pipelines such as LAVAD~\cite{zanella2024lavad} and AnomalyRuler~\cite{yang2024anomalyruler} caption frames with VLMs and aggregate temporal anomaly scores or symbolic rules via LLMs, whereas instruction-tuned multimodal systems such as Holmes-VAU~\cite{zhang2025holmesvau} unify multi-granularity anomaly scoring with textual explanation. Most closely related to our efficiency goal, MoG-VLM~\cite{dawoud2026mogvlm} employs motion heuristics to dynamically gate when an expensive VLM is invoked. While adaptive triggering lowers average compute on quiescent cameras, content-dependent scheduling introduces stochastic burst latency during sustained activity—precisely when multi-camera patrol budgets are tightest. PATROL-VL pursues the orthogonal systems regime: we \emph{lock} VLM patrol calls to a deterministic periodic budget ($0.2\,\mathrm{Hz}$), draw structured System-1 severity scoring inspiration from VideoJev~\cite{zhu2026videojev}, and ask how much sub-interval temporal ordering a sub-millisecond kinematic student can recover between fixed anchors while preserving stateless QA on the shared 4B backbone.

\textbf{Surveillance narrations and statistical metric auditing.}
Our weak-supervision curriculum leverages multi-view surveillance severity priors from CCTV-Anomaly~\cite{zhang2026thinking} and temporally localized surveillance descriptions from UCF-Crime Annotation (UCA)~\cite{yuan2024uca} strictly for leak-free offline window selection. Crucially, our evaluation methodology follows Hanley and McNeil's pairwise concordance formulation of ROC-AUC~\cite{hanley1982meaning}, paired cluster-bootstrap resampling~\cite{efron1993bootstrap}, and the recent critical audit of Abdulaziz and Bondarev~\cite{abdulaziz2026auditing}, who showed that corpus-pooled frame ROC-AUC in weakly supervised anomaly detection can remain artificially inflated by static camera-scene bias even when intra-video temporal localization approaches chance. Reporting paired within-video and pooled contrasts simultaneously prevents inter-camera calibration from masquerading as temporal patrol precision.

\clearpage
\section{Dual-Rate Architecture and Anchored Potential Learning}\label{sec:method}

PATROL-VL couples a high-capacity semantic reader operating on a sparse periodic patrol clock with an ultra-compact kinematic student operating on a dense $1\,\mathrm{Hz}$ clock, while exposing the shared reader to asynchronous, caller-directed video QA (\cref{fig:architecture}). Let $t \in \{0, 1, \dots, T-1\}$ index one-second causal decision ticks measured from the first complete four-second observation window (i.e., physical stream time $t_{\mathrm{phys}} = t + 4\,\mathrm{s}$), and let
\begin{equation}
  k(t) \;=\; 5 \lfloor t / 5 \rfloor
  \label{eq:schedule}
\end{equation}
denote the index of the most recent scheduled VLM refresh under period $P = 5\,\mathrm{s}$. Where unambiguous, we write $k$ for $k(t)$.

\input{figs/fig2_architecture.tex}

\subsection{Asymmetric Visual Tokenization and Stateless Dual Output Heads}\label{sec:reader}

Every invocation of the foundation reader initializes \texttt{Qwen3.5-4B}~\cite{qwen35} (equipped with a frozen parent video-QA LoRA adapter of $6.19\mathrm{M}$ parameters trained for $256$ updates) from a clean state, with no carried key-value cache, prior dialogue history, or recurrent hidden vector. Given a causal four-second window $[t_{\mathrm{phys}}-4, t_{\mathrm{phys}}]$, we sample $16$ evenly spaced source frames rounded to integer indices, resize each RGB frame via bicubic interpolation to $288\times 224$, and pair frames with relative timestamps. To preserve spatial acuity near the decision boundary while bounding quadratic attention cost, the native vision processor groups the $16$ frames into eight consecutive temporal pairs and applies \emph{asymmetric spatiotemporal pooling}: the six older pairs are spatially pooled to $4\times 4$ tokens each ($96$ tokens), whereas the two most recent pairs retain full $7\times 9$ spatial grids ($126$ tokens), yielding exactly $222$ visual tokens per window.

From this shared multimodal representation, two strictly isolated execution paths diverge:

\textbf{On-demand explicit-window QA path.}
When an analyst supplies a time interval (either the latest window or an earlier historical span retrieved from retained storage) alongside a free-form natural-language query, the reader executes a standalone forward pass using its original language-modeling vocabulary head and decodes autoregressively via greedy search. Neither the scalar anomaly offset nor the triage prompt enters the QA context, preventing circular score rationalization.

\textbf{Scheduled severity log-odds triage path.}
At refresh ticks $k \in \{0, 5, 10, \dots\}$, the reader evaluates a fixed structured prompt presenting three ordered severity candidates: \emph{Normal} (routine activity without visible incident), \emph{Abnormal} (suspicious behavior, theft, break-in, or vandalism), and \emph{Danger} (fire hazard, vehicle incident, medical emergency, or violence). Avoiding autoregressive token generation altogether, a rank-32 LoRA adapter ($\alpha=64$)~\cite{hu2022lora} modulates the final self-attention output projection $W_o$. Let $\bm{h}_q \in \R^{2560}$ and $\{\bm{h}_c\}_{c \in \mathcal{C}} \subset \R^{2560}$ denote the RMS-normalized~\cite{zhang2019rmsnorm} final residuals at the assistant decision position and the terminal token of each candidate option $c \in \{\mathrm{normal}, \mathrm{abnormal}, \mathrm{danger}\}$. Learned linear query and key maps $W_q, W_k \in \R^{256\times 2560}$ project these states onto $\ell_2$-normalized embeddings $\hat{\bm{q}}$ and $\hat{\bm{k}}_c$, yielding scaled cosine logits $\ell_c = 10\,\langle \hat{\bm{q}}, \hat{\bm{k}}_c \rangle + \beta_0$ with shared scalar bias $\beta_0$. We define the composite semantic anomaly log-odds anchor as the log-sum-exp contrast of non-normal severities against normality:
\begin{equation}
  z(k) \;=\; \log\!\Bigl(\exp\bigl(\ell_{\mathrm{abnormal}}(k)\bigr) + \exp\bigl(\ell_{\mathrm{danger}}(k)\bigr)\Bigr) \;-\; \ell_{\mathrm{normal}}(k).
  \label{eq:logodds}
\end{equation}

\subsection{Kinematic Tile Representation and the 6,816-Parameter Motion Potential}\label{sec:motion}

To track rapid visual dynamics at $1\,\mathrm{Hz}$ without invoking the 4B transformer, we construct an invariant, parameter-free kinematic front end. At each tick $t$, we sample $17$ evenly spaced frames across the trailing four-second window (including both endpoints), convert them to grayscale, and area-downsample each frame to $80\times 64$ pixels. Taking elementwise absolute differences between consecutive samples yields $16$ temporal difference maps of resolution $80\times 64$. Partitioning each map into non-overlapping $8\times 8$ spatial tiles, averaging pixel intensities within each tile, and applying a logarithmic dynamic-range compression $\phi(x) = \log(1 + x)$ produces a compact spatiotemporal motion volume $X_t \in \R^{16 \times 8 \times 10}$, standardized by a single global scalar mean and standard deviation estimated on the training split.

A lightweight convolutional student $f_\theta: \R^{16\times 8\times 10} \to \R$ maps $X_t$ to an uncalibrated scalar potential:
\begin{equation}
  H_t \;=\; \mathrm{SiLU}\!\Bigl(\mathrm{Conv}_{3\times 3}^{24\to 24}\!\bigl(\mathrm{SiLU}(\mathrm{Conv}_{1\times 1}^{16\to 24}(X_t))\bigr)\Bigr), \qquad
  f_\theta(X_t) \;=\; \bm{w}_2^{\top}\,\mathrm{SiLU}\!\Bigl(W_1 \bigl[\,\overline{H}_t \;\oplus\; \widehat{H}_t\,\bigr] + \bm{b}_1\Bigr),
  \label{eq:student_arch}
\end{equation}
where $\overline{H}_t, \widehat{H}_t \in \R^{24}$ denote global spatial mean and spatial max pooling across the $8\times 10$ grid, $W_1 \in \R^{24\times 48}$, and $\bm{w}_2 \in \R^{24}$ is bias-free. In total, $f_\theta$ comprises exactly \textbf{6,816 trainable parameters} ($16\times 24 + 24 = 408$ in $\mathrm{Conv}_{1\times 1}$; $24\times 24\times 9 + 24 = 5{,}208$ in $\mathrm{Conv}_{3\times 3}$; $48\times 24 + 24 = 1{,}176$ in $W_1,\bm{b}_1$; and $24$ in $\bm{w}_2$). Crucially, $f_\theta$ receives \emph{no} video identifier, camera metadata, absolute timestamp, prompt embedding, or class prior, enforcing strict translation to unseen scenes. Rescaling $f_\theta(X_t)$ by the seed-specific training teacher mean $\mu_z$ and standard deviation $\sigma_z$ expresses the motion potential in native reader log-odds units: $u(t) = \sigma_z f_\theta(X_t) + \mu_z$.

\subsection{Pairwise Finite-Difference Distillation and Drift-Free Anchoring}\label{sec:training}

Dense teacher scores $z(t)$ across distinct recordings combine two components: a scene-dependent static baseline (reflecting camera geometry, illumination, and background clutter) and transient event-driven variations. Because a purely local motion tensor $X_t$ cannot infer the static semantic baseline of a novel camera, forcing $f_\theta$ to regress raw teacher levels directly conflates kinematic sensitivity with unobservable scene intercepts.

We therefore formulate student learning as \textbf{pairwise finite-difference distillation}. Let $y(t) = (z(t) - \mu_z)/\sigma_z$ denote the standardized dense teacher log-odds on training sequences. Drawing intra-video tick pairs $(i, j)$ separated by causal horizons $1 \le j - i \le 4$ seconds—matching the maximum four-second span between scheduled refreshes—we minimize the smooth-$L_1$ (Huber) penalty $\rho_\beta$~\cite{huber1964robust} with quadratic-to-linear transition $\beta = 0.5$:
\begin{equation}
  \Ldiff(\theta) \;=\; \rho_{0.5}\!\Bigl(\bigl[f_\theta(X_j) - f_\theta(X_i)\bigr] \;-\; \bigl[y(j) - y(i)\bigr]\Bigr),
  \qquad
  \rho_{0.5}(r) \;=\;
  \begin{cases}
    r^2, & |r| < 0.5, \\
    |r| - 0.25, & |r| \ge 0.5.
  \end{cases}
  \label{eq:ldiff}
\end{equation}
As a tightly matched experimental control, we train an identical architecture on the exact same minibatches of pairs $(i,j)$ using direct level regression, $\Labs(\theta) = \tfrac{1}{2}\bigl[\rho_{0.5}(f_\theta(X_i) - y(i)) + \rho_{0.5}(f_\theta(X_j) - y(j))\bigr]$.

At deployment, both students drive the identical \textbf{anchored potential update rule}:
\begin{equation}
  s(t) \;=\; z(k) \;+\; u(t) \;-\; u(k), \qquad k = 5\lfloor t/5 \rfloor.
  \label{eq:update}
\end{equation}

\begin{propositionbox}[label=prop:drift]{Baseline Cancellation and Drift-Free Boundary Consistency}
Let $z(t) = \alpha_v + \tilde{z}(t)$ decompose the teacher log-odds on video $v$ into an arbitrary video-wide constant intercept $\alpha_v \in \R$ and a time-varying residual $\tilde{z}(t)$. Then:
\begin{enumerate}[leftmargin=1.5em, itemsep=1.5pt, topsep=2pt]
  \item \textbf{Scene-intercept invariance:} For every intra-video pair $(i, j)$, the finite-difference target $y(j) - y(i) = [\tilde{z}(j) - \tilde{z}(i)]/\sigma_z$ eliminates $\alpha_v$ identically, freeing $f_\theta$ from fitting unobservable scene baselines.
  \item \textbf{Exact anchor interpolation \& non-accumulating error:} Evaluating \cref{eq:update} at any refresh tick $t = k$ yields $s(k) = z(k)$ identically. Defining the latched offset $b_k \coloneqq z(k) - u(k)$, the online state machine requires $O(1)$ scalar memory ($b_k$), never sums sequential step increments $\sum_{\tau=k+1}^t \hat{\delta}_\tau$, and resets any anchor-estimation discrepancy completely upon the next VLM call $k + 5$.
\end{enumerate}
\end{propositionbox}

To illustrate \cref{eq:update} concretely on the causal trace in \cref{fig:architecture}(04): at anchor $k = 4\,\mathrm{s}$, the 4B reader outputs $z(4) = -4.96$ and the motion student outputs $u(4) = 5.63$, latching $b_4 = -4.96 - 5.63 = -10.59$. At skipped tick $t = 8\,\mathrm{s}$, pedestrian motion subsides slightly to $u(8) = 5.14$, producing $s(8) = -10.59 + 5.14 = -5.45$, whereas the zero-order hold remains frozen at $-4.96$ (values rounded to two decimals; exact float64 audit in \cref{sec:supplement}).

\subsection{Analytical Decomposition of Within-Video Ranking Gains}\label{sec:decomp_theory}

Why should updating a score between five-second anchors improve frame-level ROC-AUC across a minute-long recording? Within a mixed video containing both positive (anomalous) and negative (normal) frames, ROC-AUC equals the Mann--Whitney expectation $\E[C]$ over a uniformly drawn positive--negative frame pair $(t^+, t^-)$~\cite{hanley1982meaning}, where the pairwise concordance credit is $C = \mathbb{I}[s(t^+) > s(t^-)] + \tfrac{1}{2}\mathbb{I}[s(t^+) = s(t^-)]$. Let $H$ denote the corresponding credit under the five-second hold $z(k(t))$, and let $B \coloneqq \mathbb{I}[k(t^+) = k(t^-)]$ indicate that both frames fall within the \emph{same} five-second refresh block.

\begin{propositionbox}[label=prop:decomp]{Exact Intra- and Cross-Block ROC-AUC Decomposition}
For any mixed recording with same-block pair mass $\Prb(B) \in [0, 1]$, a zero-order hold assigns identical scores $z(k(t^+)) = z(k(t^-))$ on $B$, yielding $\E[H \mid B] = \tfrac{1}{2}$. Consequently, the within-video ROC-AUC change $\Delta\AUC \coloneqq \AUC(s) - \AUC(z\circ k)$ decomposes additively into:
\begin{equation}
  \Delta\AUC \;=\; \underbrace{\Prb(B)\,\Bigl[\E(C \mid B) - \tfrac{1}{2}\Bigr]}_{\Delta_{\mathrm{intra}}\;\text{(intra-block tie resolution)}} \;+\; \underbrace{\Prb(\neg B)\,\E(C - H \mid \neg B)}_{\Delta_{\mathrm{cross}}\;\text{(cross-block order modification)}},
  \label{eq:decomp}
\end{equation}
where $\Delta_{\mathrm{intra}} \le \tfrac{1}{2}\Prb(B)$ universally, with equality achieved if and only if $u(t)$ orders every same-block positive--negative pair strictly without ties.
\end{propositionbox}

\Cref{prop:decomp} yields a sharp diagnostic test. If a high-frequency student merely acted as a local tie-breaker inside five-second plateaus, its total improvement could never exceed $\tfrac{1}{2}\Prb(B)$, and a lexicographic comparator $\mathrm{Lex}(t) \coloneqq (z(k(t)),\, u(t))$—which preserves all strict VLM orderings $z(k_1) \neq z(k_2)$ across blocks and invokes $u(t)$ solely to break exact ties—would capture the entire gain. Any improvement beyond $\mathrm{Lex}(t)$ (up to measure-zero inter-block VLM ties) proves that the motion offset actively \emph{reverses} erroneous strict VLM orderings across refresh boundaries. We compute $\Delta_{\mathrm{intra}}$ and $\Delta_{\mathrm{cross}}$ per video before averaging over recordings and seeds.

\section{Experimental Protocol, Weak Supervision, and Uncertainty}\label{sec:protocol}

\subsection{Two-Stage Reader Adaptation and Matched Student Distillation}

\textbf{Stage I: Multi-severity decision pretraining.}
Starting from the frozen update-256 video-QA parent checkpoint, we initialized the JEV decision projections and final-attention LoRA on $3{,}326$ distinct surveillance clips from CCTV-Anomaly~\cite{zhang2026thinking} ($2{,}842$ incident clips mapped by coarse category into \emph{Abnormal} vs.\ \emph{Danger} proxies, plus $484$ short normal clips occupying $530$ balanced schedule slots, excluding all $336$ calibration, development, and holdout clips). An initial two-view projection operated on the concatenated mean and signed half-difference of two 8-frame views ($5{,}120 \to 256$); retaining the mean-state subspace ($2{,}560 \to 256$) exactly reproduces single-view inference when both views coincide.

\textbf{Stage II: Leak-free UCA bag adaptation.}
To adapt the single-view 16-frame scorer to untrimmed surveillance dynamics without test-set contamination, we audited all $1{,}165$ candidate training entries in UCA~\cite{yuan2024uca}, removing $214$ entries sharing source identities with UCF-Crime test videos, $8$ entries with duration discrepancies exceeding $0.5\,\mathrm{s}$, and $2$ entries lacking valid four-second causal support. From the remaining $941$ clean sources, we paired completed event-caption endpoints with temporally separated routine-context windows from the same recording ($5\text{--}120\,\mathrm{s}$ apart, with a $\ge 1\,\mathrm{s}$ buffer outside event spans) and a distinct normal video to form $106$ balanced triplets ($78$ training, $28$ validation, stratified by whether the event precedes or follows routine context). Crucially, UCA text captions guide offline window selection only and \emph{never} enter any model prompt. Each reader seed ($17, 23, 41$) adapted for $96$ AdamW~\cite{loshchilov2019adamw} steps (batch size $16$ triplets, projection LR $5\times 10^{-5}$, LoRA LR $2\times 10^{-5}$) by minimizing an equal-weight softplus bag objective that elevates $\log\bigl(\tfrac{1}{2}[\exp z_{\mathrm{event}} + \exp z_{\mathrm{context}}]\bigr)$ above $z_{\mathrm{normal}}$ without imposing an artificial ordering between event and context windows.

\textbf{Matched student fitting.}
Each of the $78$ training triplets contributes two causal 1\,Hz trajectories of up to $12$ ticks—one centered on the event endpoint and one on the normal source ($156$ sequences, $1{,}853$ dense teacher ticks)—yielding $5{,}852$ overlapping intra-video pairs $(i,j)$ with $j-i \in \{1,\dots,4\}$. For each seed $\in \{17, 23, 41\}$, we train one difference student ($\Ldiff$) and one absolute student ($\Labs$) from identical weight initializations and identical pair minibatches ($400$ AdamW updates, batch size $64$ pairs, initial LR $2\times 10^{-3}$ with cosine decay to zero, weight decay $0.01$, global gradient-norm clip $1.0$), retaining the terminal step-$400$ weights with zero post-hoc checkpoint selection.

\begin{table}[!ht]
\centering
\caption{\textbf{Dataset coverage, causal evaluation support, and per-seed 4B VLM call budgets.} Training extracts dense 1\,Hz teacher targets around weak endpoints; all other 4B read counts reflect the deployed $0.2\,\mathrm{Hz}$ sparse policy per seed. Frame and positive counts cover the evaluated causal suffix ($t_{\mathrm{phys}} \ge 4\,\mathrm{s}$); \emph{Mixed} denotes recordings containing both normal and anomalous frames on that suffix.}
\label{tab:data}
{\sffamily\small
\begin{tabular*}{\textwidth}{@{\extracolsep{\fill}}lrrrrrr@{}}
\toprule
\textbf{\color{NavyInk}Split} &
\textbf{\color{NavyInk}Videos} &
\textbf{\color{NavyInk}1\,Hz Ticks} &
\textbf{\color{NavyInk}4B Reads} &
\textbf{\color{NavyInk}Evaluated Frames} &
\textbf{\color{NavyInk}Positive Frames} &
\textbf{\color{NavyInk}Mixed Videos} \\
\midrule
UCF train (student distillation) & 156 & 1,853 & 1,853 & --- & --- & --- \\
UCF validation (teacher agreement) & 56 & 667 & 167 & --- & --- & --- \\
\midrule
UCF-Crime test (30\,fps causal replay) & 290 & 36,028 & 7,334 & 1,077,008 & 83,533 & 139 \\
ShanghaiTech test (24\,fps zero-shot) & 107 & 1,374 & 321 & 30,519 & 15,274 & 101 \\
\bottomrule
\end{tabular*}}
\end{table}

\subsection{Causal Frame Alignment and Cluster-Bootstrap Inference}

We evaluate full test recordings causally from the first complete four-second window ($t_{\mathrm{phys}} = 4\,\mathrm{s}$) through the end of each file on UCF-Crime ($30\,\mathrm{fps}$)~\cite{sultani2018realworld} and the $24\,\mathrm{fps}$ semi-supervised test split of ShanghaiTech~\cite{luo2017revisit} (\cref{tab:data}). Standard UCF temporal spans are treated as one-based inclusive frame intervals clipped to file bounds. The unobserved four-second warmup prefix is excluded rather than back-filled, and each $1\,\mathrm{Hz}$ decision score is carried forward causally across the subsequent second of frames. Because this strict online protocol discards warmup prefixes and forbids non-causal temporal smoothing, absolute AUC levels are not directly comparable to offline bi-directional leaderboard numbers.

For every policy, we compute within-video ROC-AUC (weighting all mixed recordings equally) and pooled ROC-AUC (across all evaluated frames, including single-class normal videos) independently for each seed $s \in \{17, 23, 41\}$, then report the three-seed mean. Uncertainty is quantified via $5{,}000$ \textbf{paired cluster-bootstrap resamples}~\cite{efron1993bootstrap} drawn over unique SHA-256 video file hashes (seed \texttt{1701}): each draw resamples recordings with replacement while keeping all policies and all three seeds paired on the exact same resampled video set, yielding percentile $95\%$ confidence intervals conditional on the three trained fits. Because both public benchmarks informed earlier architectural iterations, we prespecified the within-video UCF-Crime contrast ($\text{Difference Update} - \text{5\,s Hold}$) prior to student fitting as our locked primary endpoint, treating secondary and post-hoc contrasts as descriptive diagnostics.

\section{Empirical Results at a Fixed \texorpdfstring{0.2\,Hz}{0.2 Hz} Reader Budget}\label{sec:results}

Averaged across the three end-to-end seeds, replacing zero-order score holding with the anchored difference update improves within-video ROC-AUC on \textbf{$86$ of $139$} mixed UCF-Crime recordings ($61.9\%$) and \textbf{$68$ of $101$} mixed ShanghaiTech recordings ($67.3\%$), lowering scores on the remaining $53$ and $33$. On the prespecified primary contrast (\cref{tab:main,tab:comparisons}), within-video ROC-AUC rises from $59.15\%$ to $62.45\%$ on UCF-Crime, a paired gain of \textbf{$+3.30$ percentage points} ($95\%$ CI $[1.30, 5.26]$). Under zero-shot cross-dataset transfer to ShanghaiTech—where neither the VLM decision adapter nor the motion student observed any campus training footage—within-video ROC-AUC rises from $49.22\%$ to $60.75\%$, a paired gain of \textbf{$+11.54$ points} ($[6.44, 16.71]$). Both improvements maintain a strictly positive sign across every individual seed pair (\cref{sec:supplement}).

\begin{table}[!ht]
\centering
\caption{\textbf{Frame-level ROC-AUC (\%) across reader-free, sparse 0.2\,Hz, and dense 1\,Hz regimes.} \textbf{W} averages ROC-AUC equally across mixed recordings; \textbf{P} pools all evaluated frames across the dataset (including purely normal videos). \textbf{SH} denotes ShanghaiTech. Policies in the upper block require zero VLM inference; all five $5\,\mathrm{s}$ policies execute the exact same scheduled 4B calls; the bottom row invokes the 4B VLM every second. The shaded row indicates the prespecified primary method.}
\label{tab:main}
{\sffamily\small
\begin{tabular*}{\textwidth}{@{\extracolsep{\fill}}lrrrrr@{}}
\toprule
\textbf{\color{NavyInk}Scoring Policy} &
\textbf{\color{NavyInk}UCF W (\%)} &
\textbf{\color{NavyInk}UCF P (\%)} &
\textbf{\color{NavyInk}SH W (\%)} &
\textbf{\color{NavyInk}SH P (\%)} &
\textbf{\color{NavyInk}4B Period} \\
\midrule
Elapsed time (monotone clock diagnostic) & 43.71 & 37.46 & 27.74 & 36.66 & None \\
Raw mean log-motion energy & 65.20 & 65.98 & 53.96 & 53.29 & None \\
Unanchored absolute student ($u_{\mathrm{abs}}(t)$ only) & 65.23 & 65.07 & 56.85 & 51.68 & None \\
Unanchored difference student ($u_{\mathrm{diff}}(t)$ only) & 66.29 & 63.84 & 56.58 & 53.81 & None \\
\midrule
Hold latest 4B score ($z(k)$) & 59.15 & 76.17 & 49.22 & 41.27 & 5\,s \\
Lexicographic tie-break only ($(z(k), u(t))$) & 59.77 & 76.17 & 51.45 & 41.29 & 5\,s \\
Linear scalar-motion update & 60.87 & 76.42 & 54.24 & 44.16 & 5\,s \\
Anchored absolute-student update & 62.71 & 75.22 & 60.58 & 51.96 & 5\,s \\
\primaryrow \textbf{\color{TealDark}Anchored difference update (PATROL-VL)} & \textbf{\color{TealDark}62.45} & \textbf{\color{TealDark}76.12} & \textbf{\color{TealDark}60.75} & \textbf{\color{TealDark}49.83} & \textbf{\color{TealDark}5\,s} \\
\midrule
Dense 4B reader counterfactual (1\,Hz) & 66.25 & 77.40 & 57.92 & 48.23 & 1\,s \\
\bottomrule
\end{tabular*}}
\end{table}

\begin{table}[!ht]
\centering
\caption{\textbf{Paired within-video ROC-AUC contrasts against baseline and counterfactual policies.} Entries report percentage-point differences (\emph{Anchored Difference Update minus Comparator}) and paired $95\%$ cluster-bootstrap confidence intervals across 5,000 video-hash draws. The linear motion baseline fits a single least-squares slope from training changes in spatially averaged log-motion energy to teacher score changes.}
\label{tab:comparisons}
{\sffamily\small
\begin{tabular*}{\textwidth}{@{\extracolsep{\fill}}lrr@{}}
\toprule
\textbf{\color{NavyInk}Comparator Policy (Difference Update minus Row)} &
\textbf{\color{NavyInk}UCF-Crime ($n = 139$)} &
\textbf{\color{NavyInk}ShanghaiTech ($n = 101$)} \\
\midrule
Hold latest 4B score (primary / transfer baseline) & \posgain{$+3.30$} \enspace \ci{1.30}{5.26} & \posgain{$+11.54$} \enspace \ci{6.44}{16.71} \\
Linear scalar-motion update & $+1.58$ \enspace \ci{$-$0.24}{3.37} & \posgain{$+6.51$} \enspace \ci{2.34}{10.85} \\
Anchored absolute-student update & $-0.26$ \enspace \ci{$-$1.80}{1.32} & $+0.18$ \enspace \ci{$-$2.80}{3.16} \\
Unanchored difference student ($u_{\mathrm{diff}}(t)$ alone) & $-3.84$ \enspace \ci{$-$7.97}{0.30} & $+4.17$ \enspace \ci{$-$0.65}{8.92} \\
Dense 4B reader at 1\,Hz (5$\times$ VLM compute) & $-3.80$ \enspace \ci{$-$6.61}{$-$1.01} & $+2.83$ \enspace \ci{$-$2.01}{7.49} \\
\bottomrule
\end{tabular*}}
\end{table}

\begin{figure}[!ht]
\centering
\begin{tikzpicture}[x=1cm, y=1cm, font=\sffamily]

  \draw[fill=white, draw=BorderHair, line width=0.55pt, rounded corners=2pt]
    (0, 0) rectangle (17.15, 5.42);
  \fill[SurfaceBg] (0.02, 4.82) rectangle (17.13, 5.40);
  \draw[SilverGrid, line width=0.5pt] (0, 4.82) -- (17.15, 4.82);

  \node[anchor=west, font=\sffamily\fontsize{8.3}{10}\selectfont\bfseries, text=Obsidian]
    at (0.28, 5.11) {Within-Video Localization vs.\ Cross-Video Pooled Calibration Spectrum};

  \filldraw[fill=Sapphire, draw=white, line width=0.5pt] (11.55, 5.11) circle (2.2pt);
  \node[anchor=west, font=\sffamily\fontsize{7.2}{8.8}\selectfont\bfseries, text=Sapphire]
    at (11.68, 5.11) {Within-Video AUC ($W$)};
  \node[diamond, fill=Champagne, draw=white, inner sep=1.15pt, line width=0.45pt] at (14.78, 5.11) {};
  \node[anchor=west, font=\sffamily\fontsize{7.2}{8.8}\selectfont\bfseries, text=Champagne]
    at (14.92, 5.11) {Pooled AUC ($P$)};

  \fill[SapphireSoft] (0.12, 1.04) rectangle (17.03, 1.46);
  \fill[Sapphire] (0.12, 1.04) rectangle (0.18, 1.46);

  \draw[SilverGrid, line width=0.5pt] (0.26, 3.04) -- (16.92, 3.04);
  \draw[SilverGrid, line width=0.5pt] (0.26, 0.98) -- (16.92, 0.98);

  \node[font=\sffamily\fontsize{7.5}{9}\selectfont\bfseries, text=Obsidian] at (7.92, 4.54)
    {a\hspace{0.4em}UCF-Crime (Untrimmed Surveillance)};
  \node[font=\sffamily\fontsize{7.5}{9}\selectfont\bfseries, text=Obsidian] at (13.80, 4.54)
    {b\hspace{0.4em}ShanghaiTech (Zero-Shot Transfer)};

  \foreach \v in {55, 60, 65, 70, 75, 80} {
    \pgfmathsetmacro{\xp}{5.20 + (\v - 55)*0.215}
    \draw[SilverGrid, line width=0.4pt] (\xp, 0.56) -- (\xp, 4.34);
    \node[font=\sffamily\fontsize{6.8}{8}\selectfont, text=SlateMuted] at (\xp, 0.36) {\v\%};
  }

  \foreach \v in {40, 45, 50, 55, 60, 65} {
    \pgfmathsetmacro{\xp}{11.25 + (\v - 40)*0.215}
    \draw[SilverGrid, line width=0.4pt] (\xp, 0.56) -- (\xp, 4.34);
    \node[font=\sffamily\fontsize{6.8}{8}\selectfont, text=SlateMuted] at (\xp, 0.36) {\v\%};
  }

  \node[anchor=west, font=\sffamily\fontsize{6.1}{7.5}\selectfont\bfseries, text=Pewter] at (0.28, 4.22) {NO VLM (1\,HZ)};
  \node[anchor=west, font=\sffamily\fontsize{6.1}{7.5}\selectfont\bfseries, text=Sapphire] at (0.28, 2.84) {0.2\,HZ VLM + 1\,HZ};


  \foreach \yy/\lbl/\uw/\up/\sw/\sp/\ishigh in {
    3.96/{Raw mean log-motion}/65.20/65.98/53.96/53.29/0,
    3.60/{Absolute student alone}/65.23/65.07/56.85/51.68/0,
    3.24/{Difference student alone}/66.29/63.84/56.58/53.81/0,
    2.60/{Hold latest 4B score (5\,s)}/59.15/76.17/49.22/41.27/0,
    2.26/{Lexicographic tie-break}/59.77/76.17/51.45/41.29/0,
    1.92/{Linear motion update}/60.87/76.42/54.24/44.16/0,
    1.58/{Anchored absolute update}/62.71/75.22/60.58/51.96/0,
    1.24/{PATROL-VL (Anchored diff.)}/62.45/76.12/60.75/49.83/1,
    0.76/{Dense 4B counterfactual (1\,Hz)}/66.25/77.40/57.92/48.23/0
  } {
    \ifnum\ishigh=1
      \node[anchor=west, font=\sffamily\fontsize{7.4}{8.8}\selectfont\bfseries, text=Sapphire] at (0.28, \yy) {\lbl};
    \else
      \node[anchor=west, font=\sffamily\fontsize{7.3}{8.8}\selectfont, text=BodyInk] at (0.28, \yy) {\lbl};
    \fi

    \pgfmathsetmacro{\uxw}{5.20 + (\uw - 55)*0.215}
    \pgfmathsetmacro{\uxp}{5.20 + (\up - 55)*0.215}
    \ifnum\ishigh=1
      \draw[Sapphire, line width=1.25pt] (\uxw, \yy) -- (\uxp, \yy);
      \filldraw[fill=Sapphire, draw=white, line width=0.55pt] (\uxw, \yy) circle (2.3pt);
      \node[diamond, fill=Champagne, draw=white, inner sep=1.2pt, line width=0.5pt] at (\uxp, \yy) {};
    \else
      \draw[Pewter!65!white, line width=0.9pt] (\uxw, \yy) -- (\uxp, \yy);
      \filldraw[fill=Sapphire!80!Pewter, draw=white, line width=0.45pt] (\uxw, \yy) circle (1.85pt);
      \node[diamond, fill=Champagne!85!Pewter, draw=white, inner sep=1.0pt, line width=0.4pt] at (\uxp, \yy) {};
    \fi

    \pgfmathsetmacro{\sxw}{11.25 + (\sw - 40)*0.215}
    \pgfmathsetmacro{\sxp}{11.25 + (\sp - 40)*0.215}
    \ifnum\ishigh=1
      \draw[Sapphire, line width=1.25pt] (\sxw, \yy) -- (\sxp, \yy);
      \filldraw[fill=Sapphire, draw=white, line width=0.55pt] (\sxw, \yy) circle (2.3pt);
      \node[diamond, fill=Champagne, draw=white, inner sep=1.2pt, line width=0.5pt] at (\sxp, \yy) {};
    \else
      \draw[Pewter!65!white, line width=0.9pt] (\sxw, \yy) -- (\sxp, \yy);
      \filldraw[fill=Sapphire!80!Pewter, draw=white, line width=0.45pt] (\sxw, \yy) circle (1.85pt);
      \node[diamond, fill=Champagne!85!Pewter, draw=white, inner sep=1.0pt, line width=0.4pt] at (\sxp, \yy) {};
    \fi
  }

  \draw[->, >=Latex, Champagne, line width=0.75pt, densely dotted] (7.10, 3.24) -- (9.58, 3.24);
  \node[anchor=south, font=\sffamily\fontsize{6.2}{7.5}\selectfont\bfseries, text=Champagne]
    at (8.42, 3.25) {VLM anchor adds $+12.3$ pooled pts};

\end{tikzpicture}
\caption{\textbf{Structural divergence between intra-recording localization ($W$, circles) and corpus-pooled calibration ($P$, diamonds) across visual scoring policies.}
\textbf{(a)} On UCF-Crime, reader-free kinematic models cluster tightly around $64\text{--}66\%$ on both metrics: they localize motion shifts inside fixed views effectively but lack semantic scene baselines across cameras. Periodic 4B anchoring lifts pooled calibration by $+12.28$ points to $76.12\%$, while PATROL-VL pulls within-video localization rightward from $59.15\%$ to $62.45\%$ without degrading pooled ranking.
\textbf{(b)} Under zero-shot transfer to ShanghaiTech, where unadapted 4B anchors alone rank poorly ($49.22\%$ $W$, $41.27\%$ $P$), kinematic potential updates drive large gains across both metrics ($60.75\%$ $W$, $49.83\%$ $P$).}
\label{fig:spectrum}
\end{figure}
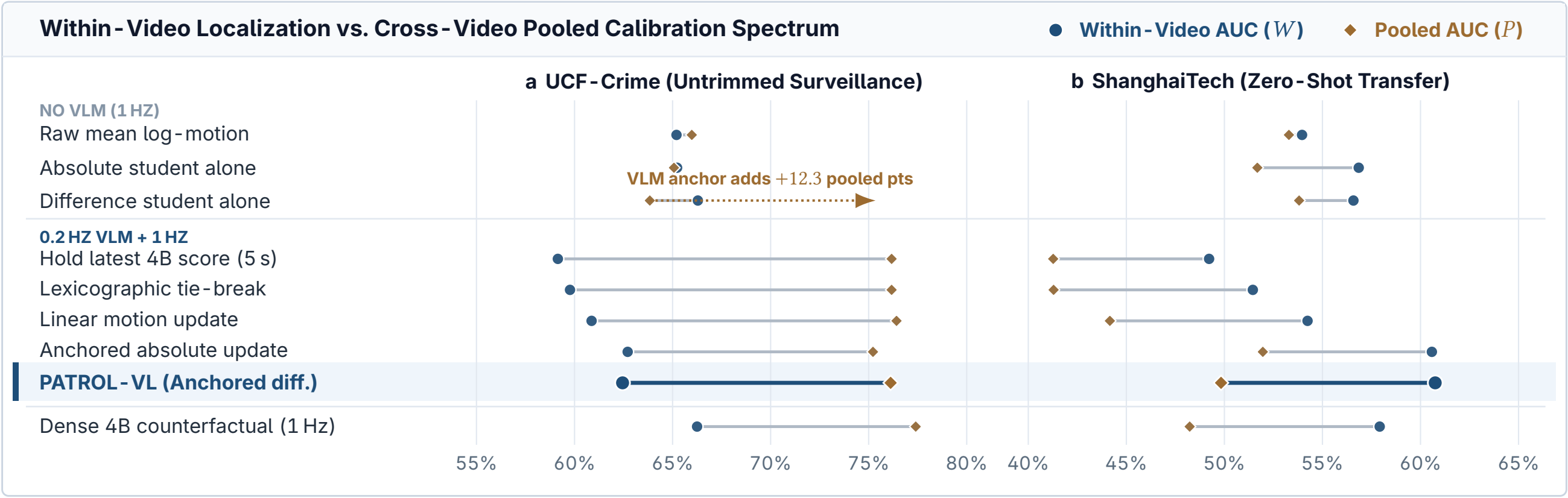

\begin{insightbox}{Empirical Insight 1: The Within-Video vs.\ Pooled Calibration Dichotomy}
Comparing the reader-free rows against the anchored rows in \cref{tab:main} and the paired dumbbell spectrum in \cref{fig:spectrum} reveals a striking structural tension. On UCF-Crime, the unanchored 6.8K-parameter difference student \emph{alone} attains $66.29\%$ within-video AUC (and raw log-motion energy reaches $65.20\%$), exceeding the VLM-anchored policy's $62.45\%$ in point estimate (paired difference $-3.84$ points $[-7.97, 0.30]$). Yet when frames are pooled across recordings, the unanchored student drops to $63.84\%$, whereas VLM anchoring elevates pooled AUC by \textbf{$+12.28$ points to $76.12\%$}. Semantic VLM anchors supply crucial inter-scene context that separates normal recordings from anomalous ones, but imperfect $0.2\,\mathrm{Hz}$ teacher resets can occasionally perturb locally informative kinematic trajectories within a fixed camera view.
\end{insightbox}

\textbf{Parity of finite-difference and absolute distillation under potential updates.}
Because both neural students share the identical 6,816-parameter architecture, standardization scale, teacher targets, and pair minibatches—and because \cref{eq:update} subtracts $u(k)$ from $u(t)$ at inference regardless of training loss—directly regressing standardized scores ($\Labs$) yields within-video AUC within $0.26$ points of difference training ($\Ldiff$) on both datasets (\cref{tab:comparisons}). On pooled UCF-Crime frames, $\Ldiff$ outperforms $\Labs$ by $+0.89$ points ($[0.17, 1.59]$), whereas the sign reverses on ShanghaiTech ($-2.13$ points $[-4.51, 0.27]$). Neither objective dominates universally once deployed through the difference recurrence, though $\Ldiff$ proves substantially more sensitive to true temporal alignment (\cref{sec:supplement}) and yields markedly lower teacher log-odds error (\cref{sec:cost}).

\textbf{Pooled ranking behavior.}
Relative to holding $z(k)$, the difference update alters pooled UCF-Crime AUC by just $-0.05$ points ($[-0.52, 0.42]$)—preserving the VLM's corpus-wide calibration without proving formal statistical equivalence. On ShanghaiTech, where the zero-shot VLM hold performs poorly across pooled clips ($41.27\%$), motion updating lifts pooled AUC by $+8.55$ points ($[5.35, 11.99]$) to $49.83\%$, which nonetheless remains near random guessing across heterogeneous campus scenes and cannot support a global alert threshold.

\section{Mechanistic Dissection: Cross-Boundary Reordering and Timing Controls}\label{sec:mechanisms}

\subsection{Why Tie Breaking Cannot Explain the Gain}

In UCF-Crime, recordings are relatively long relative to the five-second refresh period, so only $\Prb(B) = 5.44\%$ ($[3.71\%, 7.50\%]$) of positive--negative frame pairs fall inside the same refresh block; on shorter ShanghaiTech clips, $\Prb(B) = 31.65\%$ ($[26.81\%, 36.55\%]$). By \cref{prop:decomp}, \emph{any} method restricted to breaking ties within five-second plateaus is mathematically bounded above by $\tfrac{1}{2}\Prb(B) = 2.72$ points on UCF-Crime and $15.82$ points on ShanghaiTech. On UCF-Crime, PATROL-VL's observed $+3.30$-point gain strictly surpasses this oracle intra-block ceiling.

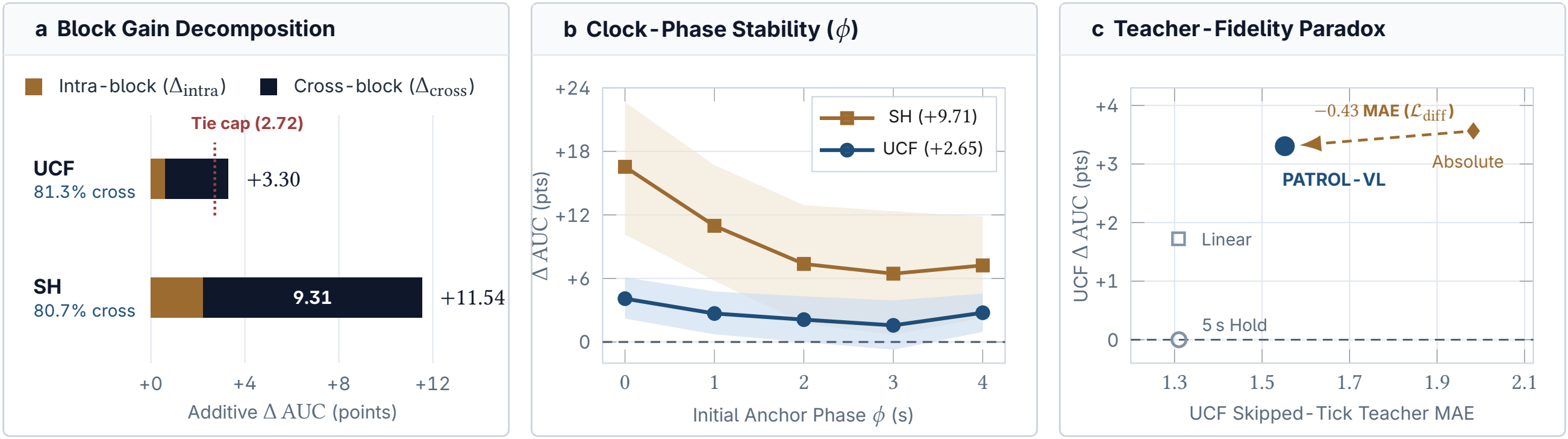
\begin{figure}[t!]
\centering
\begin{tikzpicture}[x=1cm, y=1cm, font=\sffamily]

  \draw[fill=white, draw=BorderHair, line width=0.55pt, rounded corners=2pt]
    (0, 0) rectangle (5.55, 4.75);
  \fill[SurfaceBg] (0.02, 4.18) rectangle (5.53, 4.73);
  \draw[SilverGrid, line width=0.5pt] (0, 4.18) -- (5.55, 4.18);

  \node[anchor=west, font=\sffamily\fontsize{8.0}{9.5}\selectfont\bfseries, text=Obsidian]
    at (0.22, 4.45) {a\hspace{0.42em}Block Gain Decomposition};

  \fill[Champagne] (0.24, 3.74) rectangle (0.42, 3.92);
  \node[anchor=west, font=\sffamily\fontsize{6.7}{8}\selectfont, text=BodyInk] at (0.48, 3.83) {Intra-block ($\Delta_{\mathrm{intra}}$)};
  \fill[Obsidian] (2.82, 3.74) rectangle (3.00, 3.92);
  \node[anchor=west, font=\sffamily\fontsize{6.7}{8}\selectfont, text=BodyInk] at (3.06, 3.83) {Cross-block ($\Delta_{\mathrm{cross}}$)};

  \foreach \v in {0, 4, 8, 12} {
    \pgfmathsetmacro{\xp}{1.62 + \v*0.258}
    \draw[SilverGrid, line width=0.4pt] (\xp, 0.80) -- (\xp, 3.52);
    \node[font=\sffamily\fontsize{6.8}{8}\selectfont, text=SlateMuted] at (\xp, 0.58) {+\v};
  }
  \node[font=\sffamily\fontsize{6.7}{8}\selectfont, text=SlateMuted] at (3.18, 0.25)
    {Additive $\Delta\AUC$ (points)};

  \node[anchor=west, font=\sffamily\fontsize{7.4}{8.8}\selectfont\bfseries, text=Obsidian] at (0.20, 2.94) {UCF};
  \node[anchor=west, font=\sffamily\fontsize{6.2}{7.5}\selectfont, text=Sapphire] at (0.20, 2.68) {81.3\% cross};
  \pgfmathsetmacro{\uIn}{1.62 + 0.6168*0.258}
  \pgfmathsetmacro{\uTot}{1.62 + 3.3036*0.258}
  \pgfmathsetmacro{\uCap}{1.62 + 2.7207*0.258}
  \fill[Champagne] (1.62, 2.60) rectangle (\uIn, 3.04);
  \fill[Obsidian] (\uIn, 2.60) rectangle (\uTot, 3.04);
  \node[anchor=west, font=\sffamily\fontsize{7.1}{8.5}\selectfont\bfseries, text=Obsidian] at (\uTot+0.07, 2.82) {$+3.30$};
  \draw[MutedRose, line width=0.85pt, densely dotted] (\uCap, 2.42) -- (\uCap, 3.22);
  \node[anchor=south, font=\sffamily\fontsize{6.1}{7.2}\selectfont\bfseries, text=MutedRose] at (\uCap+0.36, 3.20)
    {Tie cap (2.72)};

  \node[anchor=west, font=\sffamily\fontsize{7.4}{8.8}\selectfont\bfseries, text=Obsidian] at (0.20, 1.64) {SH};
  \node[anchor=west, font=\sffamily\fontsize{6.2}{7.5}\selectfont, text=Sapphire] at (0.20, 1.38) {80.7\% cross};
  \pgfmathsetmacro{\sIn}{1.62 + 2.2274*0.258}
  \pgfmathsetmacro{\sTot}{1.62 + 11.5356*0.258}
  \fill[Champagne] (1.62, 1.30) rectangle (\sIn, 1.74);
  \fill[Obsidian] (\sIn, 1.30) rectangle (\sTot, 1.74);
  \node[font=\sffamily\fontsize{6.6}{8}\selectfont\bfseries, text=white] at ({0.5*(\sIn+\sTot)}, 1.52) {9.31};
  \node[anchor=west, font=\sffamily\fontsize{7.1}{8.5}\selectfont\bfseries, text=Obsidian] at (\sTot+0.07, 1.52) {$+11.54$};

  \draw[fill=white, draw=BorderHair, line width=0.55pt, rounded corners=2pt]
    (5.80, 0) rectangle (11.35, 4.75);
  \fill[SurfaceBg] (5.82, 4.18) rectangle (11.33, 4.73);
  \draw[SilverGrid, line width=0.5pt] (5.80, 4.18) -- (11.35, 4.18);

  \node[anchor=west, font=\sffamily\fontsize{8.0}{9.5}\selectfont\bfseries, text=Obsidian]
    at (6.02, 4.45) {b\hspace{0.42em}Clock-Phase Stability ($\phi$)};

  \begin{axis}[
    at={(6.58cm, 0.80cm)},
    anchor=south west,
    width=4.42cm,
    height=3.02cm,
    scale only axis,
    xmin=-0.25, xmax=4.25,
    ymin=-2.0, ymax=24.0,
    xtick={0,1,2,3,4},
    xticklabels={$0$, $1$, $2$, $3$, $4$},
    ytick={0, 6, 12, 18, 24},
    yticklabels={0, +6, +12, +18, +24},
    tick label style={font=\sffamily\fontsize{6.8}{8}\selectfont, text=SlateMuted},
    xlabel={Initial Anchor Phase $\phi$ (s)},
    xlabel style={font=\sffamily\fontsize{6.8}{8}\selectfont, text=SlateMuted, yshift=2pt},
    ylabel={$\Delta\AUC$ (pts)},
    ylabel style={font=\sffamily\fontsize{6.8}{8}\selectfont, text=SlateMuted, yshift=-6pt},
    axis line style={draw=BorderHair},
    ymajorgrids=true,
    grid style={draw=SilverGrid, line width=0.4pt},
    legend style={
      at={(0.98, 0.97)}, anchor=north east,
      draw=BorderHair, fill=white, fill opacity=0.92,
      font=\sffamily\fontsize{6.3}{7.5}\selectfont,
      inner sep=1.8pt, row sep=0.2pt
    }
  ]
    \addplot[fill=ChampagneRibbon, draw=none, opacity=0.55, forget plot] coordinates {
      (0, 10.14) (1, 5.78) (2, 1.76) (3, 0.68) (4, 2.29)
      (4, 11.84) (3, 12.34) (2, 12.93) (1, 16.70) (0, 22.64)
    } -- cycle;

    \addplot[fill=SapphireRibbon, draw=none, opacity=0.65, forget plot] coordinates {
      (0, 2.21) (1, 0.72) (2, -0.01) (3, -0.73) (4, 0.95)
      (4, 4.57) (3, 3.93) (2, 4.31) (1, 4.77) (0, 6.10)
    } -- cycle;

    \addplot[Obsidian!45!Pewter, densely dashed, line width=0.6pt, forget plot] coordinates {(-0.25, 0) (4.25, 0)};

    \addplot[color=Champagne, line width=1.15pt, mark=square*, mark size=1.6pt] coordinates {
      (0, 16.54) (1, 10.97) (2, 7.37) (3, 6.45) (4, 7.23)
    };
    \addlegendentry{SH ($+9.71$)}

    \addplot[color=Sapphire, line width=1.2pt, mark=*, mark size=1.7pt] coordinates {
      (0, 4.09) (1, 2.69) (2, 2.11) (3, 1.57) (4, 2.76)
    };
    \addlegendentry{UCF ($+2.65$)}
  \end{axis}

  \draw[fill=white, draw=BorderHair, line width=0.55pt, rounded corners=2pt]
    (11.60, 0) rectangle (17.15, 4.75);
  \fill[SurfaceBg] (11.62, 4.18) rectangle (17.13, 4.73);
  \draw[SilverGrid, line width=0.5pt] (11.60, 4.18) -- (17.15, 4.18);

  \node[anchor=west, font=\sffamily\fontsize{8.0}{9.5}\selectfont\bfseries, text=Obsidian]
    at (11.82, 4.45) {c\hspace{0.42em}Teacher-Fidelity Paradox};

  \begin{axis}[
    at={(12.38cm, 0.80cm)},
    anchor=south west,
    width=4.42cm,
    height=3.02cm,
    scale only axis,
    xmin=1.20, xmax=2.12,
    ymin=-0.4, ymax=4.3,
    xtick={1.3, 1.5, 1.7, 1.9, 2.1},
    ytick={0, 1, 2, 3, 4},
    yticklabels={0, +1, +2, +3, +4},
    tick label style={font=\sffamily\fontsize{6.8}{8}\selectfont, text=SlateMuted},
    xlabel={UCF Skipped-Tick Teacher MAE},
    xlabel style={font=\sffamily\fontsize{6.8}{8}\selectfont, text=SlateMuted, yshift=2pt},
    ylabel={UCF $\Delta\AUC$ (pts)},
    ylabel style={font=\sffamily\fontsize{6.8}{8}\selectfont, text=SlateMuted, yshift=-6pt},
    axis line style={draw=BorderHair},
    xmajorgrids=true,
    ymajorgrids=true,
    grid style={draw=SilverGrid, line width=0.4pt},
    clip=false
  ]
    \addplot[Obsidian!45!Pewter, densely dashed, line width=0.55pt] coordinates {(1.20, 0) (2.12, 0)};

    \draw[->, >=Latex, Champagne, line width=0.85pt, densely dashed] (axis cs:1.96, 3.55) -- (axis cs:1.585, 3.32);
    \node[anchor=south, font=\sffamily\fontsize{5.9}{7}\selectfont\bfseries, text=Champagne]
      at (axis cs:1.78, 3.54) {$-0.43$ MAE ($\Ldiff$)};

    \addplot[only marks, mark=o, mark size=2.2pt, draw=Pewter, fill=white, line width=0.9pt] coordinates {(1.310, 0.00)};
    \node[anchor=west, font=\sffamily\fontsize{6.3}{7.5}\selectfont, text=SlateMuted] at (axis cs:1.335, 0.25) {5\,s Hold};

    \addplot[only marks, mark=square, mark size=1.9pt, draw=Pewter, line width=0.8pt] coordinates {(1.309, 1.723)};
    \node[anchor=west, font=\sffamily\fontsize{6.3}{7.5}\selectfont, text=SlateMuted] at (axis cs:1.335, 1.72) {Linear};

    \addplot[only marks, mark=diamond*, mark size=2.4pt, color=Champagne] coordinates {(1.983, 3.564)};
    \node[anchor=north east, font=\sffamily\fontsize{6.3}{7.5}\selectfont, text=Champagne] at (axis cs:2.08, 3.35) {Absolute};

    \addplot[only marks, mark=*, mark size=2.9pt, color=Sapphire] coordinates {(1.552, 3.304)};
    \node[anchor=north west, font=\sffamily\fontsize{6.5}{7.6}\selectfont\bfseries, text=Sapphire]
      at (axis cs:1.52, 3.05) {PATROL-VL};
  \end{axis}

\end{tikzpicture}
\caption{\textbf{Mechanistic decomposition, clock-phase invariance, and the teacher-fidelity paradox.}
\textbf{(a)} Exact decomposition (\cref{prop:decomp}) into intra-block tie breaking ($\Delta_{\mathrm{intra}}$, champagne) and cross-block strict order reversal ($\Delta_{\mathrm{cross}}$, obsidian); ${\approx}81\%$ of each benchmark's gain arises across refresh boundaries, surpassing the UCF oracle intra-block tie bound ($2.72$ points).
\textbf{(b)} Shifting the initial VLM refresh across $\phi \in \{0,\dots,4\}\,\mathrm{s}$ (shaded envelopes: 95\% paired bootstrap CIs) yields positive gains at every phase.
\textbf{(c)} Across $28{,}694$ skipped UCF-Crime ticks, $\Ldiff$ cuts teacher log-odds MAE by $0.431$ units relative to $\Labs$, yet departs further from the smooth 1\,Hz teacher than zero-order holding while boosting ground-truth frame localization by $+3.30$ points.}
\label{fig:decomposition}
\end{figure}

Evaluating \cref{eq:decomp} directly (\cref{fig:decomposition}a) reveals that intra-block tie resolution contributes $+0.62$ points ($[0.04, 1.39]$) on UCF-Crime and $+2.23$ points ($[0.43, 3.97]$) on ShanghaiTech. Lexicographic tie-breaking ($(z(k), u(t))$ in \cref{tab:main}) recovers these exact intra-block increments to two decimal places ($+0.62$ and $+2.23$ points over Hold) while producing zero cross-block gain. By contrast, continuous log-odds addition contributes \textbf{$+2.69$ points} ($[0.85, 4.53]$) across distinct blocks on UCF-Crime and \textbf{$+9.31$ points} ($[4.88, 13.89]$) on ShanghaiTech—accounting for \textbf{$81.3\%$} and \textbf{$80.7\%$} of the total ranking improvement, respectively. Thus, the primary mechanism of PATROL-VL is not plateau dithering, but calibrated cross-interval score correction that overrides stale VLM anchor orderings when motion dynamics shift rapidly.

\subsection{Deconfounding Trimming Artifacts and Temporal Structure}

A sobering diagnostic in \cref{tab:main} underscores why video anomaly benchmarks demand rigorous temporal controls: a purely deterministic \emph{elapsed-time clock} $s_{\mathrm{clock}}(t) = t$ scores $27.74\%$ within-video AUC on ShanghaiTech, meaning its negation $-t$ achieves \textbf{$72.26\%$}—outperforming every learned policy in \cref{tab:main} without inspecting a single pixel! Short trimmed test clips frequently concentrate anomalous events near characteristic relative positions. Motivated by this ShanghaiTech artifact, we audit three targeted temporal controls (\cref{tab:sensitivity}):

\begin{table}[t!]
\centering
\caption{\textbf{Temporal sensitivity and deconfounding controls.} Entries report paired within-video ROC-AUC differences (percentage points) and $95\%$ cluster-bootstrap intervals. Effective support $n$ varies across rows because each protocol restricts evaluation to recordings retaining both positive and negative frames on the required common temporal suffix or bidirectional pair set.}
\label{tab:sensitivity}
{\sffamily\small
\begin{tabular*}{\textwidth}{@{\extracolsep{\fill}}lrrrr@{}}
\toprule
\textbf{\color{NavyInk}Control Contrast} &
\textbf{\color{NavyInk}$n_{\mathrm{UCF}}$} &
\textbf{\color{NavyInk}UCF-Crime $\Delta\AUC$} &
\textbf{\color{NavyInk}$n_{\mathrm{SH}}$} &
\textbf{\color{NavyInk}ShanghaiTech $\Delta\AUC$} \\
\midrule
Five refresh phases ($\phi \in \{0,\dots,4\}\,\mathrm{s}$ mean vs.\ Hold) & 127 & \posgain{$+2.65$} \enspace \ci{1.20}{4.21} & 82 & \posgain{$+9.71$} \enspace \ci{5.70}{13.52} \\
Temporal lag alignment (Current $u$ vs.\ $5\,\mathrm{s}$-delayed $u$) & 123 & \posgain{$+3.95$} \enspace \ci{2.03}{5.94} & 73 & \posgain{$+15.38$} \enspace \ci{8.34}{22.29} \\
Direction-balanced order (PATROL-VL vs.\ Hold, clock${}=50\%$) & 121 & \posgain{$+4.26$} \enspace \ci{1.92}{6.61} & 76 & \posgain{$+15.02$} \enspace \ci{10.12}{20.07} \\
\bottomrule
\end{tabular*}}
\end{table}

\begin{itemize}[leftmargin=1.4em, itemsep=2.5pt, topsep=3pt]
  \item \textbf{Refresh-phase invariance (\cref{fig:decomposition}b).} Shifting the initial VLM call across all five possible one-second offsets $\phi \in \{0, 1, 2, 3, 4\}\,\mathrm{s}$ on the shared suffix $t_{\mathrm{phys}} \ge 8\,\mathrm{s}$ yields positive point estimates at \emph{every} phase on both benchmarks (ranging from $+1.57$ to $+4.09$ on UCF-Crime, where two individual phase CIs touch zero, and $+6.45$ to $+16.54$ on ShanghaiTech, where all five CIs exclude zero), with phase-averaged gains of $+2.65$ $[1.20, 4.21]$ and $+9.71$ $[5.70, 13.52]$.
  \item \textbf{Kinematic lag specificity.} Preserving the exact current VLM anchor $z(k)$ while substituting five-second-stale motion potentials $u(t-5) - u(k-5)$ on $t_{\mathrm{phys}} \ge 9\,\mathrm{s}$ degrades within-video AUC by $3.95$ points on UCF-Crime and $15.38$ points on ShanghaiTech, confirming that gains depend on synchronized sub-interval kinematics rather than generic score variance.
  \item \textbf{Time-direction symmetrization.} Excluding same-tick frame pairs and weighting positive-before-negative ($t^+ < t^-$) and negative-before-positive ($t^- < t^+$) comparisons equally within each recording forces \emph{every} strictly monotone function of time to score exactly $50\%$. Under this direction-balanced metric, PATROL-VL's advantage over Hold \emph{increases} to $+4.26$ points $[1.92, 6.61]$ on UCF-Crime and $+15.02$ points $[10.12, 20.07]$ on ShanghaiTech, ruling out monotone elapsed-time drift.
\end{itemize}

\section{Computational Profile and the Teacher-Fidelity Paradox}\label{sec:cost}

On the full UCF-Crime replay ($36{,}028$ causal $1\,\mathrm{Hz}$ ticks), dense evaluation invokes the 4B VLM $36{,}028$ times ($7{,}998{,}216$ visual tokens), whereas PATROL-VL's $0.2\,\mathrm{Hz}$ patrol schedule executes $7{,}334$ calls ($1{,}628{,}148$ visual tokens)—a \textbf{$79.64\%$ reduction} in foundation-model invocations. On ShanghaiTech, 4B calls drop from $1{,}374$ to $321$ ($71{,}262$ visual tokens, a \textbf{$76.64\%$ reduction}). Between refreshes, PATROL-VL processes $4\,\mathrm{Hz}$ $80\times 64$ luma samples and evaluates the 6,816-parameter student at $1\,\mathrm{Hz}$.

\begin{table}[t!]
\centering
\caption{\textbf{Single-stream model-path wall-clock latency ($\mathrm{ms}$ per 1\,Hz tick) on one NVIDIA A100-SXM4-40GB.} Measured at batch size 1 with 1 CPU thread across 50 consecutive windows (5 validation videos $\times$ 10 ticks, seed 17) after 5 warmup ticks, bracketed by explicit CUDA synchronizations (peak allocated VRAM: $8.97\,\mathrm{GiB}$; pre-decoded frames in host RAM; reference PyTorch causal-conv and gated-delta kernels).}
\label{tab:timing}
{\sffamily\small
\begin{tabular*}{\textwidth}{@{\extracolsep{\fill}}lrrrrrr@{}}
\toprule
\textbf{\color{NavyInk}Execution Path} &
\textbf{\color{NavyInk}4B Calls} &
\textbf{\color{NavyInk}Mean (ms)} &
\textbf{\color{NavyInk}Median (ms)} &
\textbf{\color{NavyInk}P95 (ms)} &
\textbf{\color{NavyInk}Anchor Mean} &
\textbf{\color{NavyInk}Skip Mean} \\
\midrule
Dense 4B reader (1\,Hz) & 50 / 50 & 542.00 & 547.02 & 552.52 & 541.08 & 542.24 \\
\primaryrow \textbf{\color{TealDark}PATROL-VL sparse update (0.2\,Hz + 1\,Hz)} & \textbf{\color{TealDark}10 / 50} & \textbf{\color{TealDark}110.94} & \textbf{\color{TealDark}0.47} & \textbf{\color{TealDark}554.89} & \textbf{\color{TealDark}552.48} & \textbf{\color{TealDark}0.56} \\
Motion potential student alone (1\,Hz) & 0 / 50 & 0.44 & 0.43 & 0.47 & 0.44 & 0.44 \\
\bottomrule
\end{tabular*}}
\end{table}

As profiled in \cref{tab:timing}, PATROL-VL lowers mean model-path latency by \textbf{$4.89\times$} ($542.00 \to 110.94\,\mathrm{ms}$) and collapses median tick latency from $547.02\,\mathrm{ms}$ to \textbf{$0.47\,\mathrm{ms}$} ($0.56\,\mathrm{ms}$ mean across the $80\%$ skipped ticks). Because every fifth tick still executes the full 4B reader synchronously, $95\text{th}$-percentile tail latency remains ${\approx}555\,\mathrm{ms}$, highlighting an architectural opportunity for pipelined asynchronous anchor execution in future serving stacks.

\subsection{Why Superior Ground-Truth Ranking Diverges from Dense Teacher Imitation}

A natural hypothesis is that the motion student improves frame-level ROC-AUC simply by reconstructing the dense $1\,\mathrm{Hz}$ VLM teacher's skipped scores $z(t)$ more faithfully than a five-second hold. Measuring reconstruction error directly in native reader log-odds units across all skipped ticks ($500$ validation, $28{,}694$ UCF-Crime, and $1{,}053$ ShanghaiTech ticks; \cref{tab:errors}) refutes this naive view.

\begin{table}[t!]
\centering
\caption{\textbf{Skipped-tick reconstruction error relative to the dense 1\,Hz 4B teacher (in reader log-odds units).} \textbf{MAE} averages video-level mean absolute errors across eligible recordings and three seeds; \textbf{RMSE} pools squared errors across all skipped ticks and seeds prior to taking the square root.}
\label{tab:errors}
{\sffamily\small
\begin{tabular*}{\textwidth}{@{\extracolsep{\fill}}lrrrrrr@{}}
\toprule
& \multicolumn{2}{c}{\textbf{\color{NavyInk}UCF Validation ($500$ skips)}} &
  \multicolumn{2}{c}{\textbf{\color{NavyInk}UCF-Crime Test ($28{,}694$ skips)}} &
  \multicolumn{2}{c}{\textbf{\color{NavyInk}ShanghaiTech ($1{,}053$ skips)}} \\
\cmidrule(lr){2-3}\cmidrule(lr){4-5}\cmidrule(l){6-7}
\textbf{\color{NavyInk}Sparse Policy} &
\textbf{\color{NavyInk}MAE} & \textbf{\color{NavyInk}RMSE} &
\textbf{\color{NavyInk}MAE} & \textbf{\color{NavyInk}RMSE} &
\textbf{\color{NavyInk}MAE} & \textbf{\color{NavyInk}RMSE} \\
\midrule
Hold latest 4B score & 1.527 & 2.133 & 1.310 & 1.848 & 0.884 & 1.474 \\
Linear scalar-motion update & 1.501 & 2.054 & 1.309 & 1.830 & 0.897 & 1.461 \\
Anchored absolute update & 2.121 & 2.843 & 1.983 & 2.552 & 1.924 & 2.643 \\
\primaryrow \textbf{\color{TealDark}Anchored difference update} & \textbf{\color{TealDark}1.687} & \textbf{\color{TealDark}2.245} & \textbf{\color{TealDark}1.552} & \textbf{\color{TealDark}2.047} & \textbf{\color{TealDark}1.397} & \textbf{\color{TealDark}1.959} \\
\bottomrule
\end{tabular*}}
\end{table}

While difference distillation dramatically reduces teacher-tracking error compared to absolute distillation ($\Delta\mathrm{MAE} = -0.433$ $[-0.595, -0.270]$ on validation, $-0.431$ on UCF-Crime, and $-0.527$ on ShanghaiTech—confirming \cref{prop:drift}'s baseline-cancellation benefit; \cref{fig:decomposition}c), it nevertheless exhibits \emph{higher} log-odds MAE than zero-order holding ($+0.160$ $[0.022, 0.297]$ on validation; $+0.242$ on UCF-Crime; $+0.514$ on ShanghaiTech). This apparent paradox admits a clear statistical explanation: the 4B teacher is trained under weak bag-level supervision and exhibits smooth temporal autocorrelation alongside imperfect frame-level localization (indeed, on ShanghaiTech, dense $1\,\mathrm{Hz}$ teacher scoring reaches $57.92\%$ within-video AUC versus PATROL-VL's $60.75\%$). Holding $z(k)$ exploits temporal smoothness to stay numerically close to $z(t)$, whereas injecting high-frequency physical motion excursions departs from the teacher's sluggish log-odds trajectory in directions that better align with ground-truth event boundaries. On UCF-Crime, where dense $1\,\mathrm{Hz}$ VLM scoring surpasses the $5\,\mathrm{s}$ hold by $+7.10$ within-video points ($66.25\%$ vs.\ $59.15\%$), PATROL-VL recovers $+3.30$ points (\textbf{$46.5\%$ of the dense VLM gap}), remaining $3.80$ points below dense scoring ($[-6.61, -1.01]$).

\textbf{Operational scope.}
These findings directly suit retrospective triage systems that already run periodic VLM reads and seek sharper intra-recording prioritization at negligible compute cost. They do \emph{not} justify autonomous alarm dispatch: establishing a deployable operating threshold requires untrimmed multi-day background streams, adjudicated event onset times, prospective detection-delay curves, and strict false-alarm budgets.

\section{Stateless Video Question Answering and Explicit Historical Replay}\label{sec:ReplayQA}

Once anomaly scores highlight candidate intervals during surveillance patrol, an investigator must inspect selected spans through natural language. PATROL-VL supports arbitrary retrospective queries by re-presenting the decoded source frames of any caller-designated window to the shared \texttt{Qwen3.5-4B} reader and decoding through its frozen language head. Because the scalar offset $b_k$ stores neither visual features nor dialogue history, historical QA relies explicitly on retained source video.

\begin{table}[!ht]
\centering
\caption{\textbf{Offline multiple-choice video QA verification on the parent \texttt{Qwen3.5-4B} grid checkpoint (update 256).} Evaluated prior to attaching the JEV triage head across 512 128-frame observations ($2\times 63$ dense recent blocks + pooled $4\times 4$ historical blocks; greedy decoding, 8-token limit; 100\% valid single-letter parse rate).}
\label{tab:qa_dev}
{\sffamily\small
\begin{tabular*}{\textwidth}{@{\extracolsep{\fill}}lrrrr@{}}
\toprule
\textbf{\color{NavyInk}Development Subset} &
\textbf{\color{NavyInk}Groups} &
\textbf{\color{NavyInk}Correct / Total} &
\textbf{\color{NavyInk}Question Acc.\ (\%)} &
\textbf{\color{NavyInk}Group Acc.\ (\%)} \\
\midrule
\href{https://github.com/doc-doc/NExT-QA}{NExT-QA}~\cite{xiao2021nextqa} (temporal reasoning) & 148 & 212 / 256 & 82.81 & 84.12 \\
\href{https://huggingface.co/datasets/lmms-lab/LLaVA-Video-178K}{LLaVA-Video-178K}~\cite{zhang2024llavavideo} (YouTube 0--30\,s \& 30--60\,s) & 256 & 237 / 256 & 92.58 & 92.58 \\
\primaryrow \textbf{\color{TealDark}Combined Parent QA Audit} & \textbf{\color{TealDark}404} & \textbf{\color{TealDark}449 / 512} & \textbf{\color{TealDark}87.70} & \textbf{\color{TealDark}89.48} \\
\bottomrule
\end{tabular*}}
\end{table}

\textbf{Parent reader QA competence.}
To document the baseline visual-linguistic capability of the frozen parent representation, \cref{tab:qa_dev} audits stored greedy predictions of the update-256 checkpoint on an internal 512-question multiple-choice development suite spanning temporal action questions from NExT-QA~\cite{xiao2021nextqa} ($256$ questions across $148$ video groups) and general comprehension questions from LLaVA-Video-178K~\cite{zhang2024llavavideo} YouTube subsets ($124$ clips $\le 30\,\mathrm{s}$ and $132$ clips $30\text{--}60\,\mathrm{s}$). Feeding $128$ frames per clip under the same asymmetric recent-dense pooling convention yields $449/512$ exact option matches (\textbf{$87.70\%$} per-question accuracy; \textbf{$89.48\%$} source-group-weighted accuracy). Because the triage LoRA is isolated to the scoring path and omitted during QA requests, QA execution invokes this exact parent model configuration.

\begin{figure}[!ht]
\centering
\begin{tikzpicture}[x=1cm, y=1cm, font=\sffamily, >=Latex]

  \draw[fill=white, draw=BorderHair, line width=0.55pt, rounded corners=2pt]
    (0, 0) rectangle (17.15, 8.38);

  \fill[SurfaceBg] (0.02, 7.50) rectangle (17.13, 8.36);
  \draw[SilverGrid, line width=0.5pt] (0, 7.50) -- (17.15, 7.50);

  \node[anchor=west, font=\sffamily\fontsize{7.8}{9.5}\selectfont\bfseries, text=Obsidian]
    at (0.28, 8.08) { Recording Timeline \& Explicit Window Selection};
  \node[anchor=east, font=\sffamily\fontsize{7.0}{8.5}\selectfont, text=SlateMuted]
    at (16.87, 8.08) {15\,s CC0 stream ($25\,\mathrm{fps}$, 375 frames) $\cdot$ Single A100 process};

  \draw[SilverGrid, line width=2.2pt] (0.80, 7.74) -- (16.20, 7.74);
  \fill[DuskPlum!16!white, draw=DuskPlum, line width=0.6pt, rounded corners=1.2pt] (0.80, 7.60) rectangle (5.20, 7.88);
  \node[font=\sffamily\fontsize{6.2}{7.4}\selectfont\bfseries, text=DuskPlum] at (3.00, 7.74) {Caller Replay $[0, 4]$\,s (Q2, Q3)};
  \fill[SapphireSoft, draw=Sapphire, line width=0.6pt, rounded corners=1.2pt] (11.80, 7.60) rectangle (16.20, 7.88);
  \node[font=\sffamily\fontsize{6.2}{7.4}\selectfont\bfseries, text=Sapphire] at (14.00, 7.74) {Current Window $[10, 14]$\,s (Q1)};

  \foreach \ts/\tx in {0/0.80, 4/5.20, 9/10.70, 10/11.80, 14/16.20} {
    \draw[Obsidian, line width=0.6pt] (\tx, 7.57) -- (\tx, 7.64);
    \node[font=\sffamily\fontsize{6.1}{7}\selectfont, text=SlateMuted] at (\tx, 7.52) [above=-3.5pt] {};
  }
  \fill[Sapphire] (5.14, 7.87) rectangle (5.26, 7.97);
  \fill[Sapphire] (10.64, 7.87) rectangle (10.76, 7.97);
  \fill[Sapphire] (16.14, 7.87) rectangle (16.26, 7.97);

  \fill[Sapphire, rounded corners=1pt] (0.28, 7.02) rectangle (0.98, 7.26);
  \node[font=\sffamily\fontsize{6.7}{8}\selectfont\bfseries, text=white] at (0.63, 7.14) {PASS A};
  \node[anchor=west, font=\sffamily\fontsize{8.1}{9.5}\selectfont\bfseries, text=Obsidian]
    at (1.10, 7.14) {Current Observation Window ($10\text{--}14\,\mathrm{s}$)};
  \node[anchor=east, font=\sffamily\fontsize{7.3}{8.8}\selectfont, text=SlateMuted]
    at (16.87, 7.14) {Display frames $250, 283, 316, 350$ (of 16 encoded)};

  \newcommand{\patrolReplay}[4]{
    \pgfmathsetmacro{\fx}{0.28 + #1*4.18}
    \node[anchor=south west, inner sep=0pt] at (\fx, #2) {#4};
    \draw[BorderHair, line width=0.5pt] (\fx, #2) rectangle (\fx+4.05, #3);
  }
  \patrolReplay{0}{4.74}{6.90}{\includegraphics[width=4.05cm, height=2.16cm]{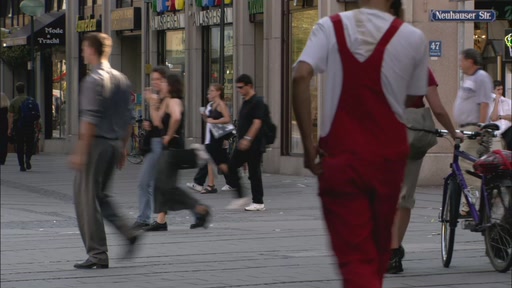}}
  \patrolReplay{1}{4.74}{6.90}{\includegraphics[width=4.05cm, height=2.16cm]{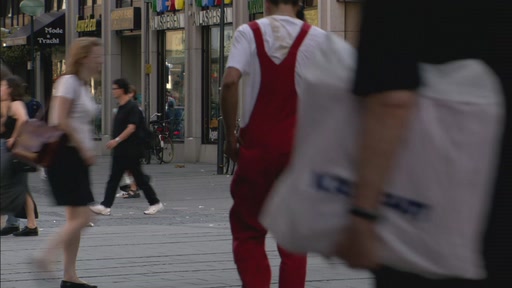}}
  \patrolReplay{2}{4.74}{6.90}{\includegraphics[width=4.05cm, height=2.16cm]{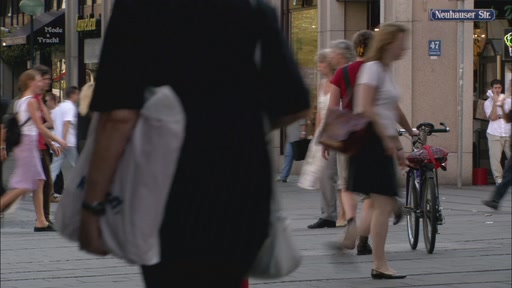}}
  \patrolReplay{3}{4.74}{6.90}{\includegraphics[width=4.05cm, height=2.16cm]{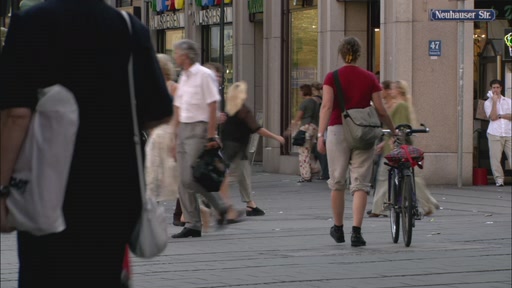}}

  \draw[fill=SurfaceBg, draw=BorderHair, line width=0.45pt, rounded corners=1.5pt]
    (0.28, 4.24) rectangle (16.87, 4.64);
  \fill[Sapphire] (0.28, 4.24) rectangle (0.34, 4.64);
  \node[anchor=west, font=\sffamily\fontsize{7.5}{9}\selectfont\bfseries, text=Sapphire] at (0.46, 4.44) {Q1};
  \node[anchor=west, font=\sffamily\fontsize{7.7}{9}\selectfont, text=BodyInk] at (1.02, 4.44)
    {\textit{``Is this indoors or outdoors?''}\hspace{0.7em}\textcolor{SlateMuted}{\fontsize{6.9}{8}\selectfont \texttt{tokens=[110494]} $\cdot$ \texttt{stop=eos}}};
  \node[anchor=east, font=\sffamily\fontsize{8.0}{9.5}\selectfont\bfseries, text=Obsidian] at (16.68, 4.44) {``Outdoors.''};

  \fill[DuskPlum, rounded corners=1pt] (0.28, 3.82) rectangle (0.98, 4.06);
  \node[font=\sffamily\fontsize{6.7}{8}\selectfont\bfseries, text=white] at (0.63, 3.94) {PASS B};
  \node[anchor=west, font=\sffamily\fontsize{8.1}{9.5}\selectfont\bfseries, text=Obsidian]
    at (1.10, 3.94) {Caller-Selected Historical Replay Window ($0\text{--}4\,\mathrm{s}$)};
  \node[anchor=east, font=\sffamily\fontsize{7.3}{8.8}\selectfont, text=SlateMuted]
    at (16.87, 3.94) {Display frames $0, 33, 66, 100$ (re-encoded statelessly)};

  \patrolReplay{0}{1.54}{3.70}{\includegraphics[width=4.05cm, height=2.16cm]{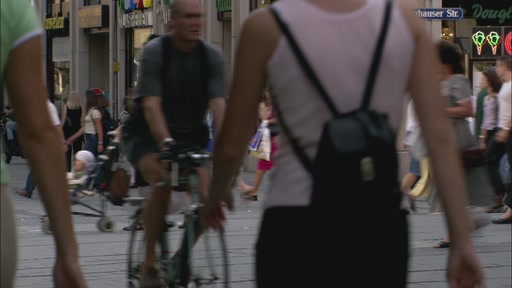}}
  \patrolReplay{1}{1.54}{3.70}{\includegraphics[width=4.05cm, height=2.16cm]{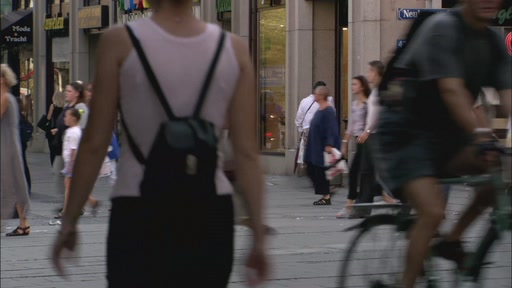}}
  \patrolReplay{2}{1.54}{3.70}{\includegraphics[width=4.05cm, height=2.16cm]{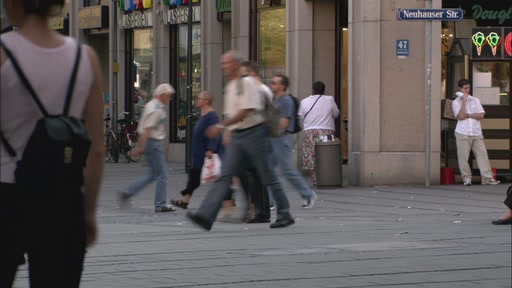}}
  \patrolReplay{3}{1.54}{3.70}{\includegraphics[width=4.05cm, height=2.16cm]{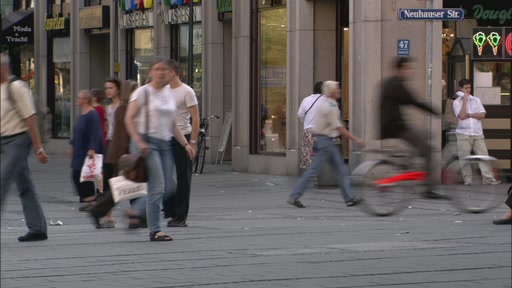}}

  \draw[fill=SurfaceBg, draw=BorderHair, line width=0.45pt, rounded corners=1.5pt]
    (0.28, 0.72) rectangle (16.87, 1.44);
  \fill[DuskPlum] (0.28, 0.72) rectangle (0.34, 1.44);
  \node[anchor=west, font=\sffamily\fontsize{7.5}{9}\selectfont\bfseries, text=DuskPlum] at (0.46, 1.24) {Q2};
  \node[anchor=west, font=\sffamily\fontsize{7.7}{9}\selectfont, text=BodyInk] at (1.02, 1.24)
    {\textit{``What are the people mainly doing?''}\hspace{0.7em}\textcolor{SlateMuted}{\fontsize{6.9}{8}\selectfont \texttt{tokens=[95772,114031,110453,1710]} $\cdot$ \texttt{eos}}};
  \node[anchor=east, font=\sffamily\fontsize{8.0}{9.5}\selectfont\bfseries, text=Obsidian] at (16.68, 1.24) {``Walking down the street.''};

  \node[anchor=west, font=\sffamily\fontsize{7.5}{9}\selectfont\bfseries, text=DuskPlum] at (0.46, 0.90) {Q3};
  \node[anchor=west, font=\sffamily\fontsize{7.7}{9}\selectfont, text=BodyInk] at (1.02, 0.90)
    {\textit{``Besides pedestrians, what vehicle is moving?''}\hspace{0.7em}\textcolor{SlateMuted}{\fontsize{6.9}{8}\selectfont \texttt{tokens=[102266]} $\cdot$ \texttt{stop=eos}}};
  \node[anchor=east, font=\sffamily\fontsize{8.0}{9.5}\selectfont\bfseries, text=Obsidian] at (16.68, 0.90) {``A bicycle.''};

  \foreach \idx/\bx/\btxt in {
    1/0.28/{1. Score $4\text{--}14$\,s (11 ticks)},
    2/4.52/{2. Run QA (Q1, Q2, Q3)},
    3/8.76/{3. Rescore ($\max|\Delta s|{=}0$)},
    4/13.00/{4. Re-ask Q2 (4/4 IDs exact)}
  } {
    \draw[fill=PlatinumBg, draw=BorderHair, line width=0.45pt, rounded corners=1.5pt]
      (\bx, 0.16) rectangle (\bx+3.87, 0.54);
    \node[font=\sffamily\fontsize{6.85}{8}\selectfont\bfseries, text=Obsidian] at (\bx+1.935, 0.35) {\btxt};
  }
  \foreach \ax in {4.18, 8.42, 12.66} {
    \draw[->, Sapphire, line width=0.8pt] (\ax, 0.35) -- (\ax+0.31, 0.35);
  }

\end{tikzpicture}
\caption{\textbf{Single-process dual-path interleaving audit on public CC0 street footage.}
The top scrubber locates the caller-supplied historical replay span ($[0, 4]\,\mathrm{s}$) and the active window ($[10, 14]\,\mathrm{s}$) relative to the 0.2\,Hz VLM anchors ($4, 9, 14\,\mathrm{s}$). Four representative frames of the 16 encoded per window are displayed with condensed English translations of the Chinese greedy exchanges (72-token limit; exact \texttt{Qwen3.5-4B} token IDs shown). The four-stage execution audit (bottom) verifies zero cross-path state contamination: all 11 anomaly log-odds scores and all four Q2 tokens reproduce identically before and after interleaved questioning.}
\label{fig:qa_replay}
\end{figure}

\textbf{Single-process dual-path interleaving audit.}
To verify that switching dynamically between scheduled log-odds triage and free-form QA introduces zero state corruption, we executed an end-to-end replay on a single A100 GPU over the unlabelled CC0 pedestrian recording (\cref{fig:qa_replay}). The process first computed the 11-second sparse anomaly trace ($t = 4\dots 14\,\mathrm{s}$, refreshes at $4, 9, 14\,\mathrm{s}$), then answered one question on the latest window ($10\text{--}14\,\mathrm{s}$) followed by two sequential questions on an explicitly re-supplied historical window ($0\text{--}4\,\mathrm{s}$) using greedy decoding (72-token limit), and finally re-ran both the 11-second triage pass and historical query Q2. All $11$ anomaly scores before and after QA matched identically to IEEE-754 floating-point precision, and repeating Q2 reproduced the exact four-token sequence (\texttt{[95772, 114031, 110453, 1710]}). While this deterministic audit confirms clean systems integration within one loaded 4B model, it does not test automated interval retrieval, score-to-text faithfulness, or QA accuracy at scale on surveillance benchmarks.

\clearpage
\section{Supplementary Audits, Offset Dynamics, and Reproducibility}\label{sec:supplement}

\subsection{Seed-Level Stability and Cumulative Anchor Smoothing}

\Cref{tab:seeds} disaggregates performance across all three independent end-to-end training seeds ($17, 23, 41$), each pairing its own UCA-adapted 4B teacher with freshly trained motion students. Every seed exhibits a consistent within-video gain ($+2.67, +3.27, +3.97$ points on UCF-Crime; $+11.61, +12.11, +10.89$ points on ShanghaiTech), with negligible pooled perturbation on UCF-Crime.

Motivated by the strong within-video performance of the unanchored student on UCF-Crime, we also tested an exploratory post-hoc estimator that treats the teacher--student discrepancy as a stationary video-wide constant rather than a local five-second anchor: replacing $b_k = z(k) - u(k)$ in \cref{eq:update} with the causal cumulative average $\bar{b}_k = \frac{1}{|\mathcal{K}_t|}\sum_{\kappa \in \mathcal{K}_t} [z(\kappa) - u(\kappa)]$ over all refreshes $\mathcal{K}_t$ observed up to time $t$ (the online least-squares intercept fit). As shown in \cref{tab:running}, cumulative averaging degrades the difference-trained model across both within-video and pooled metrics on both benchmarks ($62.45\% \to 61.02\%$ UCF W; $60.75\% \to 59.21\%$ SH W), and smoothing the VLM anchor alone without motion drops UCF within-video AUC by nearly $10$ points ($49.54\%$). Thus, teacher--student offsets drift legitimately as scene content evolves within a video, favoring local memoryless resetting at each refresh.

\begin{table}[!ht]
\centering
\caption{\textbf{Seed-level paired disaggregation.} Each seed independently adapts the 4B JEV decision LoRA/head on UCA triplets and distills a matched 6,816-parameter difference student. Gains are computed prior to two-decimal rounding.}
\label{tab:seeds}
{\sffamily\small
\begin{tabular*}{\textwidth}{@{\extracolsep{\fill}}lcrrrrr@{}}
\toprule
\textbf{\color{NavyInk}Benchmark} &
\textbf{\color{NavyInk}Seed} &
\textbf{\color{NavyInk}Hold W (\%)} &
\textbf{\color{NavyInk}PATROL-VL W (\%)} &
\textbf{\color{NavyInk}Gain W (pts)} &
\textbf{\color{NavyInk}Hold P (\%)} &
\textbf{\color{NavyInk}PATROL-VL P (\%)} \\
\midrule
UCF-Crime & 17 & 59.05 & 61.72 & \posgain{$+2.67$} & 76.08 & 75.93 \\
          & 23 & 59.14 & 62.41 & \posgain{$+3.27$} & 76.31 & 76.28 \\
          & 41 & 59.25 & 63.22 & \posgain{$+3.97$} & 76.13 & 76.14 \\
\midrule
ShanghaiTech & 17 & 49.58 & 61.19 & \posgain{$+11.61$} & 41.25 & 49.28 \\
             & 23 & 48.48 & 60.59 & \posgain{$+12.11$} & 41.39 & 50.55 \\
             & 41 & 49.60 & 60.48 & \posgain{$+10.89$} & 41.18 & 49.66 \\
\bottomrule
\end{tabular*}}
\end{table}

\begin{table}[!ht]
\centering
\caption{\textbf{Exploratory comparison of cumulative least-squares offset averaging versus latest-anchor resetting.} Frame ROC-AUC (\%), reusing frozen student checkpoints without tuning exponential forgetting factors.}
\label{tab:running}
{\sffamily\small
\begin{tabular*}{\textwidth}{@{\extracolsep{\fill}}lrrrr@{}}
\toprule
\textbf{\color{NavyInk}Anchor Offset Estimator} &
\textbf{\color{NavyInk}UCF W (\%)} &
\textbf{\color{NavyInk}UCF P (\%)} &
\textbf{\color{NavyInk}SH W (\%)} &
\textbf{\color{NavyInk}SH P (\%)} \\
\midrule
Cumulative running mean of 4B anchor alone (no motion) & 49.54 & 70.35 & 45.73 & 38.45 \\
Cumulative mean offset $\bar{b}_k$, absolute-trained student & 63.07 & 74.60 & 59.46 & 50.29 \\
Cumulative mean offset $\bar{b}_k$, difference-trained student & 61.02 & 74.02 & 59.21 & 46.77 \\
\primaryrow \textbf{\color{TealDark}Latest refresh offset $b_k = z(k) - u(k)$ (PATROL-VL)} & \textbf{\color{TealDark}62.45} & \textbf{\color{TealDark}76.12} & \textbf{\color{TealDark}60.75} & \textbf{\color{TealDark}49.83} \\
\bottomrule
\end{tabular*}}
\end{table}

\subsection{Target-Permutation Control, Media Integrity, and Exact Verification}

\textbf{Within-series target permutation.}
To test whether student distillation genuinely exploits fine-grained temporal correspondence between $X_t$ and $z(t)$ rather than merely learning a generic monotonic transform of motion magnitude scaled to teacher variance, we retrained all six students after applying a fixed random temporal permutation (seed \texttt{1701}, leaving $139/1{,}853$ positions fixed) to the teacher targets $y(t)$ within each training video—preserving exact per-video target marginals, student inputs, and test anchors. Temporally aligned difference training outperformed its permuted counterpart by \textbf{$+5.45$ within-video points} ($[3.38, 7.65]$) on UCF-Crime and \textbf{$+11.56$ points} ($[6.87, 16.19]$) on ShanghaiTech (indeed, permuted $\Ldiff$ degraded below the 5\,s Hold on UCF-Crime by $-2.15$ points). Aligned absolute training showed smaller gaps over its permuted control ($+1.20$ $[-0.01, 2.45]$ and $+4.34$ $[1.90, 6.70]$), reflecting that single-tick level regression partially survives autocorrelation disruption whereas finite-difference supervision relies critically on exact temporal alignment.

\textbf{Byte-level deduplication and numerical verification.}
SHA-256 media auditing revealed zero hash overlap between training and test splits, $289$ unique files among $290$ UCF-Crime test entries (the duplicate pair contains purely negative frames, leaving within-video AUC invariant upon removal), and one byte-identical duplicate pair among $107$ ShanghaiTech entries carrying conflicting ground-truth annotations on $83$ frames. Coupling duplicate resampling multiplicities yields our main table; excising both conflicting entries entirely shifts the ShanghaiTech within-video gain to $+11.97$ points ($[6.68, 17.13]$ across $99$ clean mixed videos). Finally, an independent explicit-frame average-rank integrator reproduces all $120$ seed-level AUC values in \cref{tab:main} to within $10^{-12}$; the causal online state machine (\texttt{Refresh(5)}) matches vectorized sparse replay across all $540{,}420$ UCF and $20{,}610$ ShanghaiTech values to within $10^{-12}$; and the standalone \texttt{portable/} learner reproduces all $42$ parameter tensors across the six student fits identically from cached arrays.

\section{Limitations, Governance, and Conclusion}

PATROL-VL demonstrates that a single 4B video-language model can support deterministic explicit-window question answering alongside low-rate semantic patrol anchoring, while a 6,816-parameter kinematic potential recovers substantial sub-interval temporal ranking precision at $0.56\,\mathrm{ms}$ per skipped second. By formulating inter-refresh updates as anchored potential differences $s(t) = z(k) + u(t) - u(k)$, the system avoids incremental drift and achieves ${\approx}81\%$ of its within-video ROC-AUC gains by correcting strict frame orderings across five-second refresh boundaries.

Several scope boundaries govern interpretation of these results. First, explicit-window QA requires retained source video and caller-specified time ranges; it neither confers autonomous long-term memory nor explains why the decision head assigned a particular log-odds value. Second, while VLM anchoring substantially improves cross-video pooled ranking over unanchored motion on UCF-Crime, direct absolute-score distillation and raw kinematic baselines remain highly competitive for purely intra-video sorting, and binary ROC-AUC evaluations cannot validate the semantic calibration of three-way severity tiers (\emph{Normal}, \emph{Abnormal}, \emph{Danger}). Third, our empirical scope spans a single 4B backbone, a fixed $5\,\mathrm{s}$ refresh period, caption-guided weak training windows that may favor visually overt incidents, and public benchmarks subject to prior architectural exposure and camera-cluster correlations beyond exact file-hash deduplication. The definitive next validation step is a strictly prospective, locked-weight evaluation over continuous multi-camera streams from unseen deployments with sustained background footage and independently adjudicated onset annotations.

\textbf{Data governance and responsible use.}
All experiments rely on established research datasets under their respective academic terms, supplemented by one public-domain CC0 clip isolated from quantitative benchmarks. The accompanying offline reproducibility package provides the complete portable student learner, exact bootstrap and block-decomposition routines, aggregate statistical digests, and deterministic build verification, while omitting private reader weights, raw surveillance media, and per-video benchmark predictions. No live alerting, biometric identification, or individual behavioral profiling is performed or endorsed by this study.


\end{document}